\documentclass[article]{IEEEtran}
\usepackage[compatibility=false]{caption}
\renewcommand\IEEEkeywordsname{Index Terms}
\IEEEoverridecommandlockouts
\usepackage{cite}
\usepackage{bm}
\usepackage{url}
\usepackage{amsmath,amssymb,amsfonts}
\usepackage{algorithm}
\usepackage{algcompatible}


\usepackage{hyperref}
\usepackage{soul}
\usepackage{graphicx}
\usepackage{epstopdf}
\usepackage{subcaption}
\usepackage{float} 
\usepackage{upgreek}
\usepackage{textcomp}
\usepackage{xcolor}
\usepackage{pgfplots}
\usepackage{adjustbox}
\usepackage{multirow}
\usepackage{diagbox}
\usepackage{makecell}
\usepackage{mwe}
\usepackage{booktabs}
\usepackage{CJKutf8}
\usepackage{algpseudocode}
\usepackage{pifont}
\usepackage{lettrine} 

\newlength\myindent
\newtheorem{proposition}{Proposition}

\newcommand{\orange}[1]{\textcolor{orange}{#1}}

\definecolor{mypink}{RGB}{219, 48, 122}

\begin{document}

\title{Adaptive Scene Change-Based Loop Closure Detection via a Pyramid- and Heap-Based Dual-Codebook}

\author{
\IEEEauthorblockN{Kuo-Liang Chung, \emph{Senior Member}, \emph{IEEE}{, and Li-Hsun Huang}}

\thanks{
{This work was supported under Grant MOST-114-2221-E-011-040-MY3 of the Ministry of Science and Technology, Taiwan.}

The authors are with the Department of Computer Science and Information Engineering, National Taiwan University of Science and Technology, Taipei 106335, Taiwan (Corresponding author: klchung01@gmail.com).}
}

\maketitle

\begin{abstract}
Loop closure detection (LCD) is a key component in simultaneous localization and mapping (SLAM) systems, as it mitigates drift accumulation and ensures global map consistency. 
In this paper, we propose an adaptive scene change-based LCD algorithm via a pyramid- and  heap-based (PH-based) dual-codebook. 
First, different from the existing table-based codebook design, we propose a PH-based dual-codebook that provides fast codeword search and update. 
In addition, a proposition is offered to guarantee the time cost reduction, but without changing the codeword search and update results. 
Second, we propose an adaptive scene change- and codeword histogram-based method, which is different from using the static thresholding mechanism in the existing methods, to search the candidate LCD images for each query image,  improving LCD accuracy. 
Based on nine public datasets, comprehensive experimental data demonstrate that on average, our LCD algorithm achieves the best LCD accuracy and the lowest runtime relative to the eleven state-of-the-art methods. 
Particularly, by employing the patch-based DINOv2 feature vectors into our algorithm, the accuracy advantage in detecting loop closure under large viewpoint changes is also illustrated.

\end{abstract}

\begin{IEEEkeywords}
Adaptive scene change-based thresholding, DINOv2 protocol, pyramid- and heap-based dual-codebook, loop closure detection (LCD), simultaneous localization and mapping (SLAM), verification process.
\end{IEEEkeywords}

\section{Introduction}
\label{sec:I}

The section is split into three subsections: the loop closure detection (LCD) problem, the outline of early works, and the outline of our research methods and contributions.

\subsection{The Loop Closure Detection Problem}
\label{subsec:I.A}

Loop closure detection (LCD), also called place recognition, is a kernel component in simultaneous localization and mapping (SLAM) systems~\cite{Davison2007,Engel2014,Garcia2015Slam,Zhang2024DynPL,wang2025segram} including the applications: autonomous navigation in robots, self-driving cars, path planning, etc. 
Given an input query image $I^{qry}$, the purpose of LCD is to find the most matched previously observed image $I^{mat}$ such that the query image and the matched image constitute a pair $(I^{qry}, I^{mat})$ served as a loop closure.
By establishing loop closure constraints, LCD effectively mitigates the accumulation of localization errors over time and enables the SLAM system to maintain a globally consistent map of the environment.

Although LCD has been extensively studied under different sensing modalities, including LiDAR-based SLAM~\cite{Kim2018ScanContext} and RGB-D SLAM~\cite{MurArtal2017ORBSLAM2}, visual LCD remains a core research problem due to its wide applicability and low hardware cost.
However, in practice, each query image is captured at different times and often under varying viewpoints, illumination conditions, or sensing configurations.
These factors introduce substantial appearance variations, making it challenging to efficiently and effectively identify the most matched image from a continuously growing database of previously observed images.
For comprehensive overviews of existing approaches and recent advances in LCD, interested readers are referred to survey papers in this field~\cite{Survey2022,Survey2024,Survey2025}.

\subsection{Outline of the Related Works}
\label{subsec:I.B}

Existing LCD methods can be broadly categorized according to their feature representations and LCD methods used. In this paper, we classify the related works into two categories: (1) scale-invariant feature transform (SIFT)~\cite{Lowe2004SIFT}, speeded-up robust features (SURF)~\cite{Bay2008SURF}, or oriented FAST and rotated BRIEF (ORB)~\cite{Rublee2011ORB} based feature representations and the related LCD methods~\cite{Bampis2018,Garcia2018}, and (2) deep learning-based feature representations and the related LCD methods. For each category, we outline its early works and briefly discuss their limitations. The representative related works are presented in more detail in Section~\ref{sec:II}.

\subsubsection{SIFT, SURF, or ORB-based feature representations and the related LCD methods}
\label{subsec:I.B.1}

Early LCD methods predominantly rely on SIFT, SURF, or ORB to extract the image features and the initial correspondence set of one image pair, combined with the bag of visual words (BoW)-based feature-retrieval strategy to efficiently find the matched image of the query image. In the fast appearance-based mapping (FAB-MAP) method~\cite{Fabmap2008}, the LCD problem is formulated as a recursive Bayes estimation problem. Subsequent extensions like the bag of binary words (BBW) method~\cite{Bampis2018} and the incremental bags of binary words for LCD (iBoW-LCD) method\cite{Garcia2018} improve scalability through dynamic trajectory segmentation and incremental dictionary updates. However, their reliance on manually designed descriptors fundamentally limits discriminative capability under significant illumination and viewpoint changes.

\subsubsection{Deep learning-based feature representations and the related LCD methods}
\label{subsec:I.B.2}

With the advancement of deep learning techniques, the feature representations used in LCD research have shifted toward deep learning-based feature representations via transforming the raw image into increasingly abstract and meaningful representations. Some global descriptor methods, such as the network vector of locally aggregated descriptors method (NetVLAD) \cite{NetVLAD} and the EfficientNet-based second-order attention VLAD method (ESA-VLAD) \cite{Xu2021ESA-VLAD}, encode images into compact embeddings for large-scale retrieval. To enhance scalability, some advanced strategies based on proximity graphs, such as the fast and incremental loop closure detection (FILD) method~\cite{An2019FILD} and its extension (FILD++)~\cite{An2022FILD++} and the hierarchical navigable small world with local motion and structure consensus (HNSW-LMSC) method~\cite{Zhang2022LMSC}, have been proposed to accelerate the search of candidate images in LCD. 
While these early deep learning methods paved the way, they often struggled with preserving local spatial details and faced substantial computational bottlenecks. 

\begin{figure*}
    \centering
    \includegraphics[width=\linewidth]{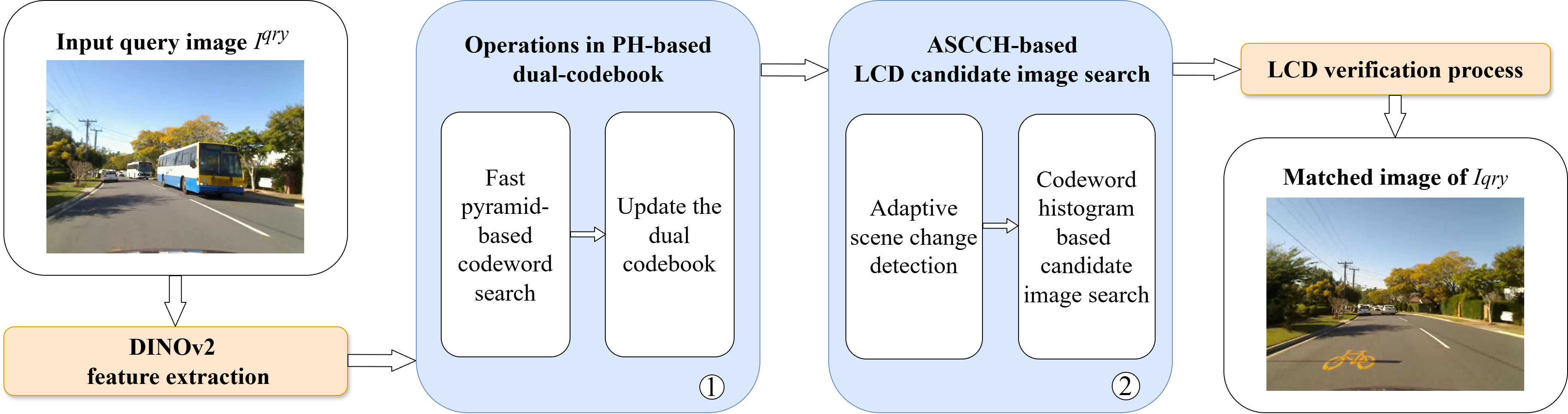}
    \caption{The flowchart of the proposed LCD algorithm. 
    Initially, the set of DINOv2 feature vectors is extracted from the query image $I^{qry}$. 
    In the first pipeline, for each feature vector, we perform codeword search in the PH-based dual-codebook $B^{dual}$, and then update $B^{dual}$. 
    In the second pipeline, the ASCCH-based method is used to find the candidate LCD images of $I^{qry}$. 
    Finally, an LCD verification process is used to determine the matched image of $I^{qry}$ as the LCD result.}
    \label{fig:pipeline}
\end{figure*}

\subsection{The Outline of Our Research Methods and Contributions}
\label{subsec:I.C}

The flowchart of the proposed LCD algorithm is depicted in Fig.~\ref{fig:pipeline}. 
In Fig.~\ref{fig:pipeline}, the first pipeline presents a pyramid- and heap-based (PH-based) dual-codebook $B^{dual}$. 
In the proposed PH-based dual-codebook, it allows fast codeword search for the DINOv2 feature vectors~\cite{2023dinov2} which will be described in detail in the first paragraph of Section~\ref{subsec:III.A}, which are extracted from the query image $I^{qry}$, and allow effective codeword swapping between the main codebook $B^{main}$ and the staging codebook $B^{stag}$ in $B^{dual}$.
The second pipeline presents the proposed adaptive scene change-and codeword histogram-based (ASCCH-based)  method to find the candidate LCD images of $I^{qry}$. 
Finally, we adopt an LCD verification process to determine the matched image of $I^{qry}$ as the LCD result.

\vskip 10pt

The three contributions of our LCD algorithm are clarified below.

\subsubsection{The first contribution}
\label{subsec:I.C.1}

The single codebook design~\cite{Ma2023LPMGC} and dual-codebook design~\cite{CH} in existing LCD methods typically rely on table-based codeword search mechanism; however, the frequent table-based codeword search and update are time-consuming.
To overcome this disadvantage, we propose a PH-based dual-codebook $B^{dual}$ consisting of a main codebook $B^{main}$ and a staging codebook $B^{stag}$. 
Specifically, we construct a mean-pyramid representation for each codeword and we also prove that the proposed fast codeword search strategy can safely discard non-promising codewords in an early codeword search stage.
Moreover, we embed the proposed codeword search strategy into a dual-heap data structure consisting of one min-heap in $B^{main}$ and one max-heap in $B^{stag}$~\cite{CH,williams1964heapsort}, enabling effective codeword update between $B^{main}$ and $B^{stag}$ for improving accuracy.

\subsubsection{The second contribution}
\label{subsec:I.C.2}

In the existing scene change-based (SC-based) LCD method~\cite{CH}, the specified similarity threshold used is static and fixed, limiting the LCD accuracy performance.
To overcome this disadvantage, we propose an adaptive scene change (ASC) detection method, in which an adaptive similarity threshold is determined in an online manner. 
Furthermore, for each query image $I^{qry}$, an ASC- and codeword histogram-based (ASCCH-based) search method is proposed to effectively find the candidate LCD images of $I^{qry}$, leading to determining the matched image of $I^{qry}$ as the LCD result.

\subsubsection{The third contribution}
\label{subsec:I.C.3}
In addition, we employ the DINOv2-based codeword design into our PH-based dual-codebook to improve LCD accuracy under large viewpoint changes.

Based on nine large-scale benchmark datasets, comprehensive experimental results demonstrate that on average, the proposed LCD algorithm achieves the best LCD accuracy, measured by the commonly used maximum recall rate at 100\% precision, compared with the eleven state-of-the-art methods: BBW~\cite{Bampis2018}, iBoW-LCD~\cite{Garcia2018}, GSOM~\cite{Kazmi2019}, BoTW~\cite{Tsintotas2021BoTW}, ESA-VLAD~\cite{Xu2021ESA-VLAD}, FILD++~\cite{An2022FILD++}, HNSW-LMSC~\cite{Zhang2022LMSC}, IASMK-LPMGC~\cite{Ma2023LPMGC}, PATCH-SALIENCY~\cite{JIN2023PatchLevel}, LSGD~\cite{ZHANG2024LSGDDN-LCD}, and DC-SC-SVM~\cite{CH}. 
In addition, the proposed algorithm exhibits a clear runtime advantage over IASMK-LPMGC, LSGD, and DC-SC-SVM. 
In terms of the two novel components: the PH-based dual-codebook and the ASCCH-based search method, an ablation study is provided to demonstrate the benefit of each component. 

The remainder of this paper is organized as follows.
Section~\ref{sec:II} introduces the representative previous LCD works.
Section~\ref{sec:III} presents the proposed PH-based dual-codebook design. 
Section~\ref{sec:IV} presents the proposed ASCCH-based method to find the three candidate images of $I^{qry}$. 
Section~\ref{sec:V} presents our LCD algorithm.
Section~\ref{sec:VI} presents comprehensive experimental results to justify the accuracy and runtime advantages of our LCD algorithm.
Section~\ref{sec:VII} makes some concluding remarks.

\section{Representative Previous Works}
\label{sec:II}

Following the two categories mentioned in Section~\ref{subsec:I.B}, the representative previous LCD works are introduced below.

\subsection{SIFT, SURF, or ORB-based feature representations and the related LCD methods}
\label{sec:II.A}

Early LCD methods predominantly rely on hand-crafted features to describe image content. 
Local keypoints are commonly detected and represented using scale- and rotation-invariant descriptors, such as SIFT~\cite{Lowe2004SIFT}, SURF~\cite{Bay2008SURF}, or binary descriptors derived from the accelerated segment test (FAST)~\cite{Rosten2006FAST} and the binary robust independent elementary features (BRIEF)~\cite{Calonder2010BRIEF}, known as ORB~\cite{Rublee2011ORB}.

To enable efficient large-scale descriptor search, the above-mentioned descriptors are quantized into visual words using a BoW representation. 
The FAB-MAP method~\cite{Fabmap2008} formulates LCD as a probabilistic inference problem by modeling visual word co-occurrence statistics to alleviate perceptual aliasing. 
Subsequently, its extension called the  FAB-MAP 2.0 method~\cite{Fabmap2011} improves scalability through incremental database updates.

To further accelerate matching efficiency, a bags-of-binary-words (BoBW) method~\cite{Galvez2012bags} was proposed via a fast indexing method.
However, the BoBW method requires an offline training phase to generate the visual vocabulary. 
To overcome this limitation, iBoW-LCD~\cite{Garcia2018} builds upon the binary BoW concept but constructs an incremental vocabulary online without prior training. 
Another limitation is the lack of temporal context. 
To address this issue, BBW~\cite{Bampis2018} relies on binary visual words coupled with sequence-level matching to enhance robustness and runtime efficiency. 
Beyond standard BoW formulations, recent studies explore alternative vocabulary structures to handle environmental variations. 
The growing self-organizing maps (GSOM) method~\cite{Kazmi2019} combines Gabor filters with self-organizing maps to adapt feature representations of each location. 
Additionally, the bag of tracked words (BoTW) method~\cite{Tsintotas2021BoTW} constructs a visual vocabulary by tracking significant keypoints across frames to dynamically reduce vocabulary size while preserving distinctiveness. 
Despite their computational efficiency, these hand-crafted methods fundamentally remain sensitive to significant illumination and viewpoint changes.

\subsection{Deep learning-based feature representations and the related LCD methods}
\label{sec:II.B}

With the advancement of deep learning techniques, the NetVLAD method~\cite{NetVLAD} introduces differentiable aggregation layers to enable end-to-end learning of compact image embeddings for obtaining global feature representations. 
To further enhance feature distinctiveness, the ESA-VLAD method~\cite{Xu2021ESA-VLAD} addresses the lack of feature correlation modeling by incorporating a second-order attention module. 

Despite the representational power of deep learning-based features, exhaustive search for similar images becomes a severe computational bottleneck as the scale of the environment expands. 
To accelerate LCD, the FILD method~\cite{An2019FILD} departs from the exhaustive search by adopting hierarchical navigable small world (HNSW) graphs to incrementally construct an online visual vocabulary. Based on the same approach, FILD++~\cite{An2022FILD++} further improves the runtime efficiency by utilizing a single convolutional neural network to simultaneously extract both global and local deep features. 
However, since global feature embeddings inherently discard the spatial arrangement of local elements, reliably rejecting false-positive loop closures during geometric verification remains challenging. To address this limitation, the HNSW-LMSC method~\cite{Zhang2022LMSC} first leverages the HNSW graph to enable extremely fast LCD based on global features. Subsequently, in the verification stage, it employs the local motion and structure consensus (LMSC) algorithm to recover structural consistency, thereby achieving better accurate geometric verification.

To preserve richer spatial information lost by global embeddings, subsequent research shifted toward mid-level and patch-level feature representations. 

Specifically, to enhance matching robustness, the incremental aggregated selective match kernels with locality preserving matching and global consensus (IASMK-LPMGC) method~\cite{Ma2023LPMGC} extracts super-features using the feature integration-based retrieval (FIRe)~\cite{superfeatures2022}, where a ResNet-50 CNN backbone and a local feature integration transformer (LIT) are used together to produce ordered super-features, and applies an aggregated selective match kernel (ASMK)~\cite{ASMK} to assist finding the candidate LCD images of $I^{qry}$, followed by LPM-GC to remove outliers in the verification process.
Addressing the vulnerability to dynamic or uninformative regions (e.g., sky or moving vehicles), the PATCH-SALIENCY method~\cite{JIN2023PatchLevel} incorporates a visual saliency predictor to explicitly weight informative patch-level features. 
Alternatively, to tackle severe viewpoint variations, the local superpixel grid descriptors (LSGD) method~\cite{ZHANG2024LSGDDN-LCD} utilizes local superpixel grid descriptors and incremental dynamic nodes to group similar scenes.

While these patch-level and super-feature based LCD methods can improve accuracy, they may suffer from severe computational bottlenecks during codeword assignment and candidate LCD images finding. 
To overcome the bottlenecks, the dual-codebook, scene change detection, and support vector machine based (DC-SC-SVM based) method~\cite{CH}, simply called the DC-SC-SVM method, was proposed. 
In this method, the SC approach can reduce the runtime to find the candidate LCD images, but the table-based codeword search in the codebook leads to a codeword search overhead. 
The min-heap and max-heap based codeword swapping mechanism can prioritize frequently appearing codewords in the dual-codebook, leading to improved accuracy.
However, the fixed similarity threshold used in the SC approach still limits LCD accuracy performance.

\begin{figure}[t]
    \centering
    
    {\includegraphics[width=0.85\linewidth]
    {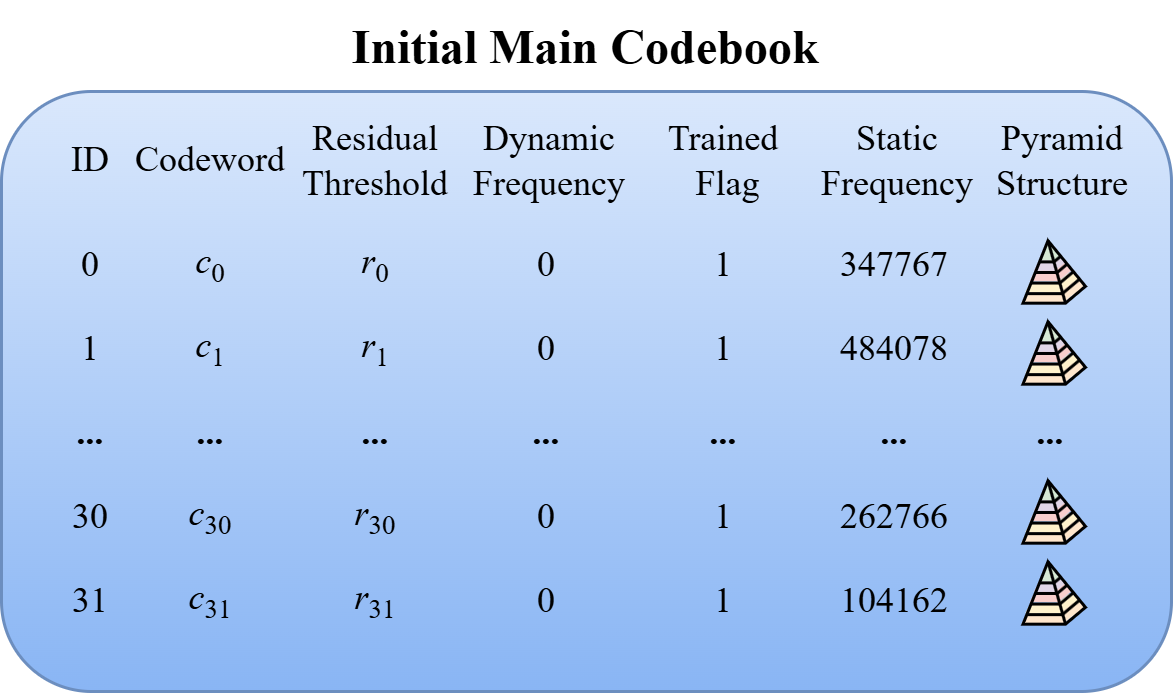}}
    \caption{Illustration of the initial main codebook structure and associated attributes.}
    \label{fig:int._codebook}
\end{figure}

\section{The Proposed Pyramid- and Heap-Based (PH-Based) Dual-Codebook}
\label{sec:III}

Our pyramid- and heap-based (PH-based) dual-codebook $B^{dual}$ also comprises a main codebook $B^{main}$ and a staging codebook $B^{stag}$.
Different from existing table-based codebook designs~\cite{Ma2023LPMGC, CH}, our PH-based dual-codebook incorporates a pyramid representation for each codeword to support a fast codeword search in $B^{dual}$. 
In addition, we show a proposition to support why the PH-based codeword search is faster than the table-based representation. 
Besides that, we employ the patch-based DINOv2 feature vectors, which are extracted from images, into the dual-codebook to improve the accuracy, particularly, in detecting loop closure under large viewpoint changes.

Based on the training dataset ``Pittsburgh-30k''~\cite{pitti-30k}, we first explain the offline construction of the initial main codebook, which contains 32 codewords, each associated with several attributes.

\subsection{Construction of the Initial Main Codebook}
\label{subsec:III.A}

The initial main codebook $B^{main}$ is built up in an offline way based on the above-mentioned training dataset.
Following the DINOv2 patch embedding procedure, each training image $I^{tra}$ is partitioned into non-overlapping RGB patches of size $14 \times 14$ pixels. 
As in the Vision Transformer architecture~\cite{vit2020}, each patch contains $14 \times 14 \times 3$ raw pixel values, which are flattened and linearly projected into a 1536-dimensional patch token using the pretrained patch embedding weights of the adopted DINOv2 backbone~\cite{2023dinov2}. 
The extracted 1536-dimensional patch token representation is referred to as a DINOv2 feature vector in this work. 
Since all training images share the same input resolution, each image produces 1530 DINOv2 feature vectors.

We then apply the K-means clustering method~\cite{kmeans1982,2023anyloc} to partition all training DINOv2 feature vectors into $K=32$ clusters, denoted as $S=\{S_0,S_1,\ldots,S_{31}\}$.
The centroid of each cluster $S_i$ serves as the representative codeword $c_i$, and the 32 centroids of $S$ constitute the initial main codebook $B^{main} = \{c_0,c_1,\ldots,c_{31}\}$.

To enable fast codeword search in $B^{dual}$ and codeword swapping between $B^{main}$ and $B^{stag}$, each codeword stores several attributes: the residual threshold $r_i$, the static frequency $f_i^s$, the dynamic frequency $f_i$, the pyramid representation $P_i$, and the trained flag indicating whether the codeword belongs to the initial codebook or was added during the online stage, as shown in Fig.~\ref{fig:int._codebook}. 
In Fig.~\ref{fig:int._codebook}, the residual threshold $r_i$ is defined as the maximum Euclidean distance between the centroid $c_i$ and any feature vector $y_j$ within its cluster $S_i$:

\begin{figure}[t] 
    \centering
    
    {\includegraphics[width=0.95\linewidth]{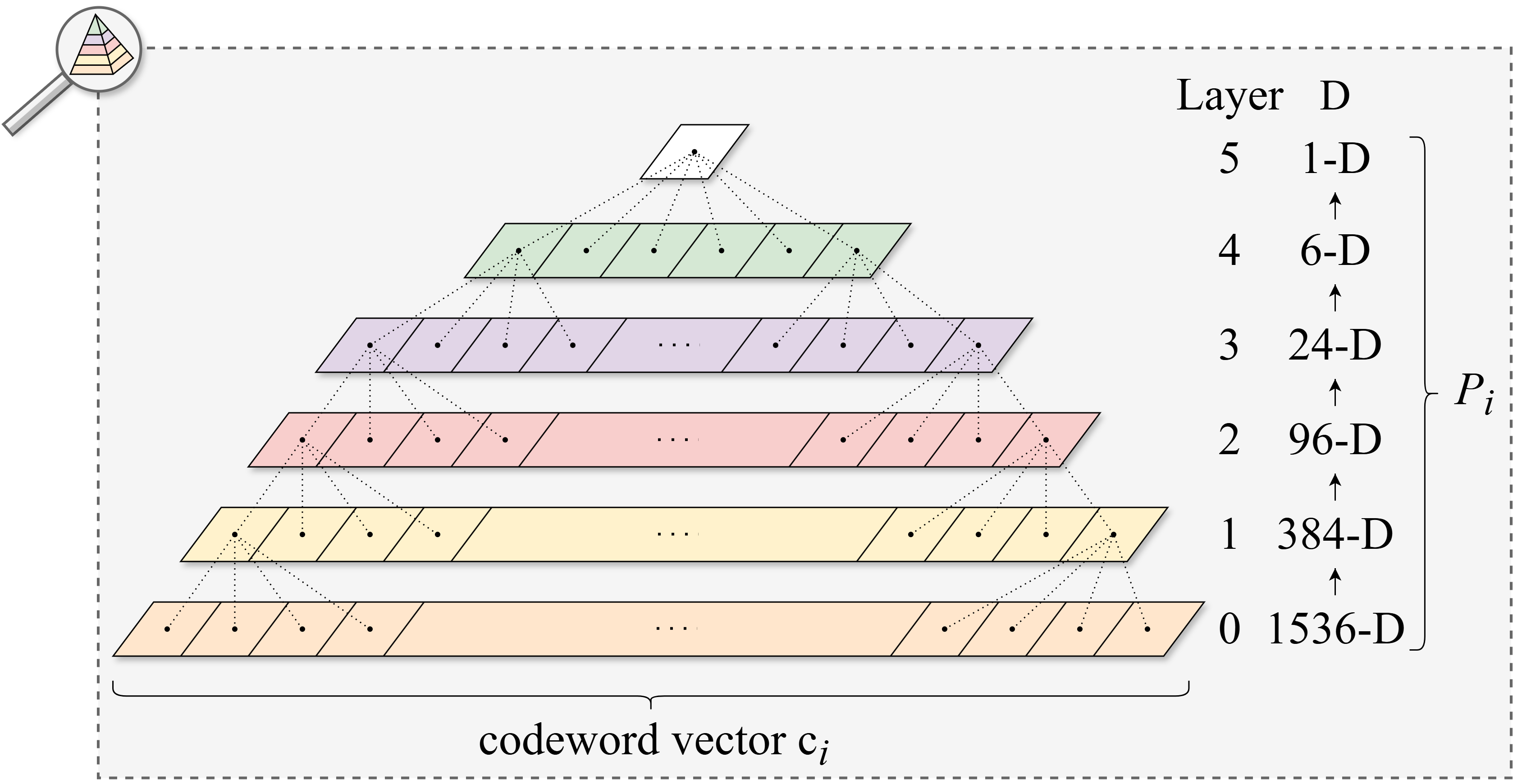}}
    
    \caption{Illustration of the mean-pyramid representation for a codeword. 
    The pyramid $P_i$ is constructed from the original 1536-D codeword $c_i$. 
    From layer 0 to layer 4, each upper layer is generated from the immediately lower layer using the 4:2:0(A) mean downsampling scheme, resulting in 384-D, 96-D, 24-D, and 6-D representations. 
    The top representation, i.e., layer 5, is then obtained by averaging the six elements of the 6-D layer.}
    \label{fig:pyramid}
\end{figure}

\begin{equation}
r_i = \max_{j=0,\,\ldots,\,|S_i|-1} \|c_i - y_j\|_2,
\end{equation}
where $y_j$ denotes the $j$-th feature vector assigned to cluster $S_i$. The static frequency $f_i^s$ is the cardinality of cluster $S_i$, denoted as $|S_i|$, reflecting the training feature count. 
Conversely, the dynamic frequency $f_i$ is initialized to zero and tracks the number of query features matched during the online stage.

As depicted in Fig.~\ref{fig:int._codebook}, each codeword $c_i$ is implemented by a pyramid structure $P_i$. 
In detail, using a 4:2:0(A) mean downsampling method~\cite{chung2022compression}, as depicted in Fig.~\ref{fig:pyramid}, each 1536-D feature vector is successively reduced to 384-D, 96-D, 24-D, and 6-D feature vectors by averaging every four entries from the immediately lower layer, but the 6-D feature vector at the fifth layer is further averaged into a 1-D scale. The 32 pyramids in Fig.~\ref{fig:int._codebook} are generated once when constructing the  initial main codebook.

\subsection{Fast Codeword Search and Effective Codeword Swapping in Dual-Codebook}
\label{subsec:III.B}

For each feature vector $f$ of the query image $I^{qry}$, it is first converted into a pyramid representation. Note that the time required for this conversion is included in the total runtime of our LCD algorithm. In the next subsection, for the feature vector $f$, we describe how the codeword search can be done fast in our PH-based dual-codebook.

\subsubsection{Fast Pyramid-Based Codeword Search}
\label{subsubsec:III.B.1}

In LCD, it is a heavy task to search the matched codeword in the main codebook $B^{main}$ for each 1536-D feature vector of the query image $I^{qry}$. 
For each query feature vector $f$, directly computing the 1536-D Euclidean distance between $f$ and all codewords in $B^{main}$ is computationally expensive. 
To reduce the time cost, the proposed pyramid representation enables a coarse-to-fine search, in which inexpensive comparisons at coarse layers are used to discard unlikely codeword candidates, leading to a runtime reduction effect. 
We now explain how the proposed pyramid-based codeword search works. 

The effectiveness of this coarse-to-fine search strategy relies on a monotonic distance property of the proposed hierarchical pyramid representation.
Let $f$ and $c_i$ denote the query feature vector and the $i$-th codeword in the main codebook $B^{main}$, respectively. 
Let $f^{(\ell)}$ and $c_i^{(\ell)}$ denote their representations at layer $\ell$, where $\ell \in \{0,1,2,3,4\}$ corresponds to the 1536-D, 384-D, 96-D, 24-D, and 6-D feature vectors, respectively and specifically, $\ell=5$ denotes the top layer with only one scale. 
As proved in Appendix~\ref{appendix.proof}, the key inequalities used in the coarse-to-fine search strategy are formulated as the following proposition.

\begin{proposition}
\label{prop:pyramid_distance_property}
\sl{For any query feature vector $f$ and codeword $c_i$, the proposed hierarchical pyramid representation satisfies the following monotonic inequality chain:
}
\vspace{1\baselineskip}
\begin{equation}
\begin{split}
6 \cdot 4^4\big\|f^{(5)}-c_i^{(5)}\big\|_2^2
&\le 4^4 \big\|f^{(4)}-c_i^{(4)}\big\|_2^2 \\
&\le 4^3 \big\|f^{(3)}-c_i^{(3)}\big\|_2^2 \le 4^2 \big\|f^{(2)}-c_i^{(2)}\big\|_2^2 \\
&\le 4 \big\|f^{(1)}-c_i^{(1)}\big\|_2^2 \le \big\|f-c_i\big\|_2^2 .
\end{split}
\label{eq:distance_chain}
\end{equation}
\end{proposition}

\vspace{0.2\baselineskip}

\noindent
To better understand why for a query feature vector, the inequality chain in Eq.~\ref{eq:distance_chain} can accelerate the codeword search in the codebook, an example is given to aid the explanation. 
Given a query feature vector $f$, our goal is to identify which of the 32 codewords in the codebook is closest to $f$. 

\vskip 10pt
We first construct the pyramid representation of the query feature vector $f$. 
Next, we compare the scale value of $f$ at the 5th layer, denoted as $f^{(5)}$, with all corresponding scale values of the 32 codewords in $B^{main}$, i.e., $c^{(5)}_0 ,\, c^{(5)}_1 ,\, ...,\,c^{(5)}_{31}$, and then relative to $f^{(5)}$, we select the candidate codeword $c_{i^*}$ with 
\begin{equation}
i^* = \arg\min_{0 \le i \le 31} \big\|f^{(5)} - c_i^{(5)}\big\|_2^2 .
\label{eq:arg_i}
\end{equation}
Furthermore, the distance between $f$ and $c_{i^*}$ i.e., $\big\|f - c_{i^*}\big\|_2^2$, is calculated, and the calculated distance is recorded as the current minimum distance $d_{\min} = \|f - c_{i^*}\|_2^2$. 
Suppose $ i^* \neq 0.$ We further calculate the distance: $6\cdot4^4||f^{(5)} - c^{(5)}_0||^2_2.$
If the calculated distance value is larger than $d_{\min}$, Eq.~(\ref{eq:distance_chain}) guarantees that its exact high-dimensional distance will also exceed $d_{\min}$. 
Therefore, we can safely prune $c_0$. 
By the same argument, we can prune the other unpromising codewords using the lightweight coarse-layer comparisons in Eq.~(\ref{eq:arg_i}) , entirely bypassing the costly high-dimensional distance evaluations while ensuring the exact nearest codeword is successfully identified.

Only the retained codewords proceed to the next finer layer. 
For these survivors, we compute their updated scaled distances to identify the new best codeword at this current layer. 
Applying the identical procedure, the exact 1536-D distance of this new best codeword is calculated to update $d_{\min}$, which is then used to prune the remaining codewords again. 
This iterative pruning process continues down to the bottom layer. 
As the pyramid representation becomes finer, the increasingly strict lower bounds progressively eliminate the vast majority of codewords. 
Ultimately, only a few highly probable codewords survive to undergo the final exact 1536-D evaluation, ensuring high codeword search efficiency.

\subsubsection{Heap-Structured Dual-Codebook Update}
\label{subsubsec:III.B.2}

After obtaining the nearest codeword of the query feature vector $f$, we update the dual-codebook according to the searched codeword.
Let $c_i \in B^{main}$ denote the nearest codeword of $f$. 
If $\|f-c_i\|_2 \le r_i$, then $f$ is considered successfully represented by $c_i$.
Accordingly, the dynamic frequency of $c_i$ is incremented by one, and the min-heap structure of $B^{main}$ is heapified. 
If $\|f-c_i\|_2 > r_i$, then $f$ is forwarded to the staging codebook $B^{stag}$ for further examination.

\vskip 10pt
Since the codewords in $B^{stag}$ are newly inserted in an online manner and are not associated with any offline training clusters, a uniform residual threshold is used for matching in $B^{stag}$, defined by

\begin{equation}
r_{max} = \max_{i=0,\,1,\,\ldots,\,K-1} r_i ,
\end{equation}
where the maximum is taken over the residual thresholds of the $K=32$ codewords in the initial main codebook.
Let $c_j \in B^{stag}$ denote the nearest codeword of the feature vector $f$ in $B^{stag}$.
If $\|f-c_j\|_2 \le r_{max}$, then $f$ is regarded as successfully represented by $c_j$, and the corresponding dynamic frequency is incremented by one.
The max-heap structure of $B^{stag}$ is then heapified.
Otherwise, $f$ is treated as a new codeword and inserted into $B^{stag}$.
For this new codeword, the static frequency is set to zero, the dynamic frequency is initialized to one, and the residual threshold is assigned as $r_{max}$.

After the above update in either $B^{main}$ or $B^{stag}$, the roots of the two heaps are compared to determine whether a codeword swapping operation is required.
Following the same codeword swapping strategy in~\cite{CH} the root of the min-Heap in $B^{main}$ corresponds to the least frequently matched codeword in the main codebook, whereas the root of the max-heap in $B^{stag}$ corresponds to the most frequently matched codeword in the staging codebook.
If the dynamic frequency of the root of $B^{stag}$ exceeds that of the root of $B^{main}$, the two root codewords are exchanged so that a more frequently matched codeword can enter $B^{main}$, and both heap structures are immediately heapified.

\section{The Proposed Adaptive Scene Change Detection Method}
\label{sec:IV}

\begin{figure}[t]
\centering
\includegraphics[width=0.96\linewidth]{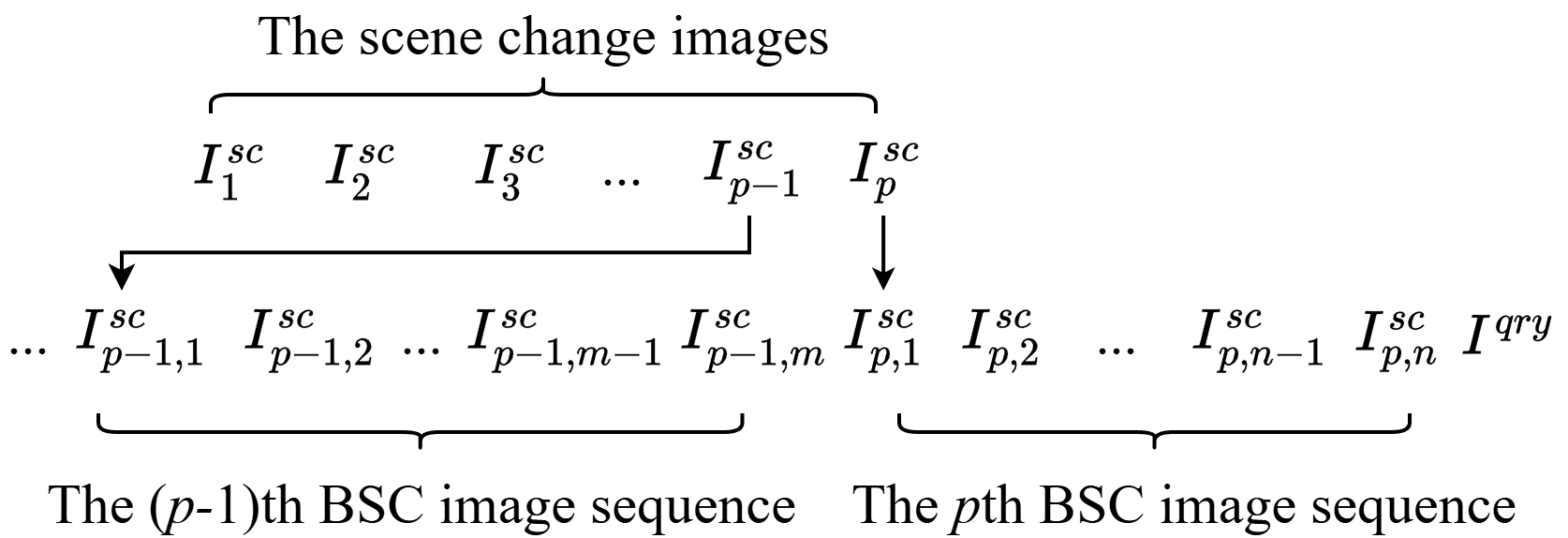}
\caption{
    Illustration of the relationship between scene change images and between-scene-change (BSC) sequences.
    The scene change images $I^{sc}_{p-1}$ and $I^{sc}_p$ correspond to the first images of the $(p-1)$th and $p$th BSC sequences, respectively.
}
\label{fig:BSC}
\end{figure}

Given a query image $I^{qry}$, each of its DINOv2 feature vectors is first assigned to the nearest codeword by using our coarse-to-fine codeword search strategy mentioned in Proposition~\ref{prop:pyramid_distance_property}. 
By aggregating these codeword assignments of $I^{qry}$, this section presents the proposed adaptive scene change (ASC) detection method to determine whether the query image $I^{qry}$ is a new scene change image. 
As depicted in Fig.~\ref{fig:BSC}, $\{I^{sc}_1, I^{sc}_2, \ldots, I^{sc}_p\}$ denotes the set of the previously detected scene change images, where $I^{sc}_1$ denotes the first scene change image and $I^{sc}_p$ is the latest scene change image before $I^{qry}$. 
The $(p-1)$th BSC image sequence is denoted by $\{I^{sc}_{p-1,1}, I^{sc}_{p-1,2}, ..., I^{sc}_{p-1,m}\}$.

\subsection{Calculate the Similarity between $I^{qry}$ and $I^{sc}_p$}
\label{subsec:IV.A}

Using the aggregated selective match kernels (ASMK) similarity operator~\cite{ASMK}, the similarity between $I^{qry}$ and $I^{sc}_p$ is  calculated by
\begin{equation}
\label{eqa:ASMK}
\begin{split}
    & Sim(I^{qry}, I^{sc}_p) = ASMK(F^{qry}, F^{sc}_p) \\
    & = \gamma(C^{qry})\gamma(C^{sc}_p)\sum_{ID(C^{qry}) \cap ID(C^{sc}_p)} \sigma(HD(\Phi(r^{qry}), \Phi(r^{sc}_p)))
\end{split}
\end{equation}

\noindent
where $F^{qry}$ and $F^{sc}_p$ denote the patch-level DINOv2 feature vector sets extracted from $I^{qry}$ and $I^{sc}_p$, respectively.
Moreover, $C^{qry}$ and $C^{sc}_p$ denote the corresponding codeword sets of $I^{qry}$ and $I^{sc}_p$, respectively, via our coarse-to-fine codeword search strategy in the PH-based dual-codebook $B^{dual}$.
$ID(\cdot)$ denotes the codeword index set, and the similarity is computed only over the shared codewords in $ID(C^{qry}) \cap ID(C^{sc}_p)$.
Here, $\gamma(\cdot)$ is a normalization factor, and $\sigma(\cdot)$ is a scalar selectivity function. 
Following the selectivity function in~\cite{ASMK}, we set $\gamma(C)=|ID(C)|^{-1/2}$ as the normalization factor, where $|ID(C)|$ denotes the number of distinct codewords in $C$, and $\sigma(d)=\max\left(0,1-\frac{2d}{1536}\right)^3$, where $d$ denotes the Hamming distance.
For each DINOv2 feature vector $f$, let $c$ denote its nearest codeword and define the residual vector as $r=f-c$.
For all feature vectors assigned to the same codeword, their residual vectors are summed to form an aggregated residual vector.
Accordingly, $r^{qry}$ and $r^{sc}_p$ in Eq.~(\ref{eqa:ASMK}) denote the aggregated residual vectors associated with the shared codewords of $I^{qry}$ and $I^{sc}_p$, respectively.
Each aggregated residual vector is then binarized element-wise as follows: for each dimension $j$ in $r$, if $r_j \leq 0$, the corresponding bit is set to 0; otherwise, it is set to 1, resulting in a 1536-bit binary vector, which is further encoded by bit packing into an integer vector $\Phi(r)$.
In addition, the similarity between two encoded aggregated residuals is measured by the Hamming distance operator $HD(\cdot,\cdot)$.

\begin{figure}[t]
    \centering

    \begin{subfigure}[b]{0.49\linewidth}
        \centering
        \includegraphics[width=\linewidth]{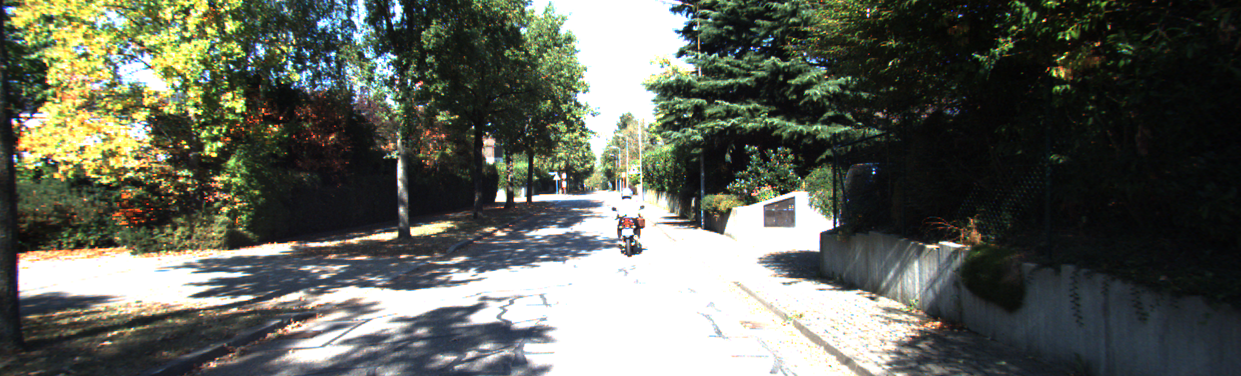}
        \caption{}
        \label{fig:distSimScore_query}
    \end{subfigure}
    \hfill
    \begin{subfigure}[b]{0.49\linewidth}
        \centering
        \includegraphics[width=\linewidth]{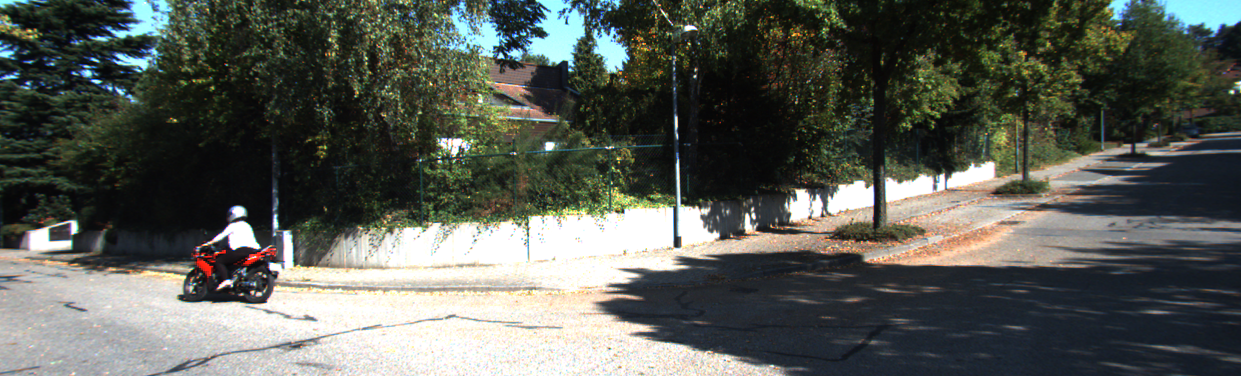}
        \caption{}
        \label{fig:distSimScore_scene_change}
    \end{subfigure}

    \vspace{0.5em}

    \begin{subfigure}[b]{0.85\linewidth}
        \centering
        \includegraphics[width=\linewidth]{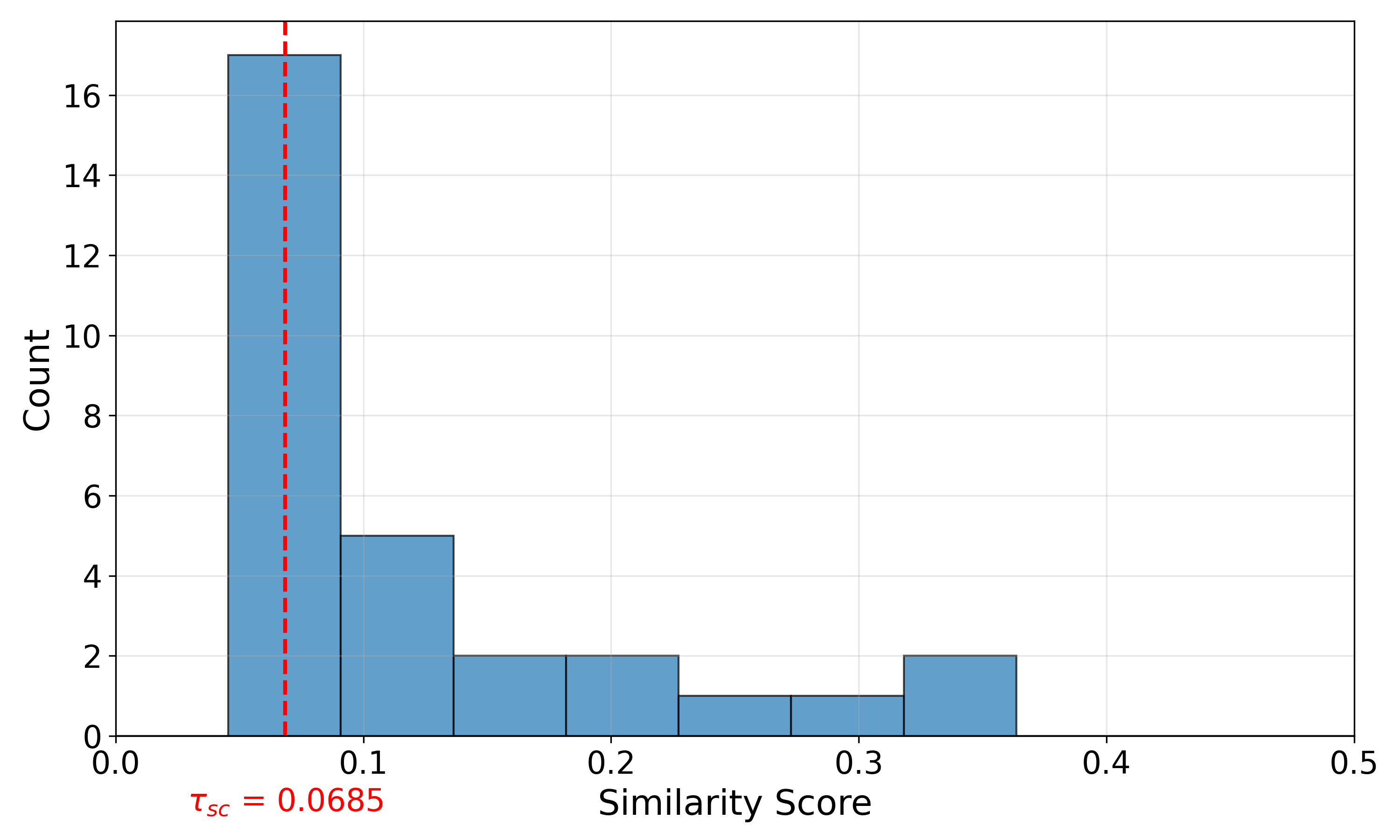}
        \caption{}
        \label{fig:distSimScore_distribution}
    \end{subfigure}

    \caption{
        One similarity score distribution example.
        (a) The query image $I^{qry}$, i.e., the 943th image in K02.
        (b) The latest scene change image of $I^{qry}$, i.e., the 909th image in K02.
        (c) The similarity score distribution of these images within the temporal interval $\Delta t_{sc}$, in which $\tau _{sc}=0.0685$ marked by a red dashed line.
    }
    \label{fig:distSimScore}
\end{figure}

\begin{figure*}[t]
    \centering
    \begin{subfigure}{0.45\textwidth}
        \centering
        \includegraphics[width=\linewidth]{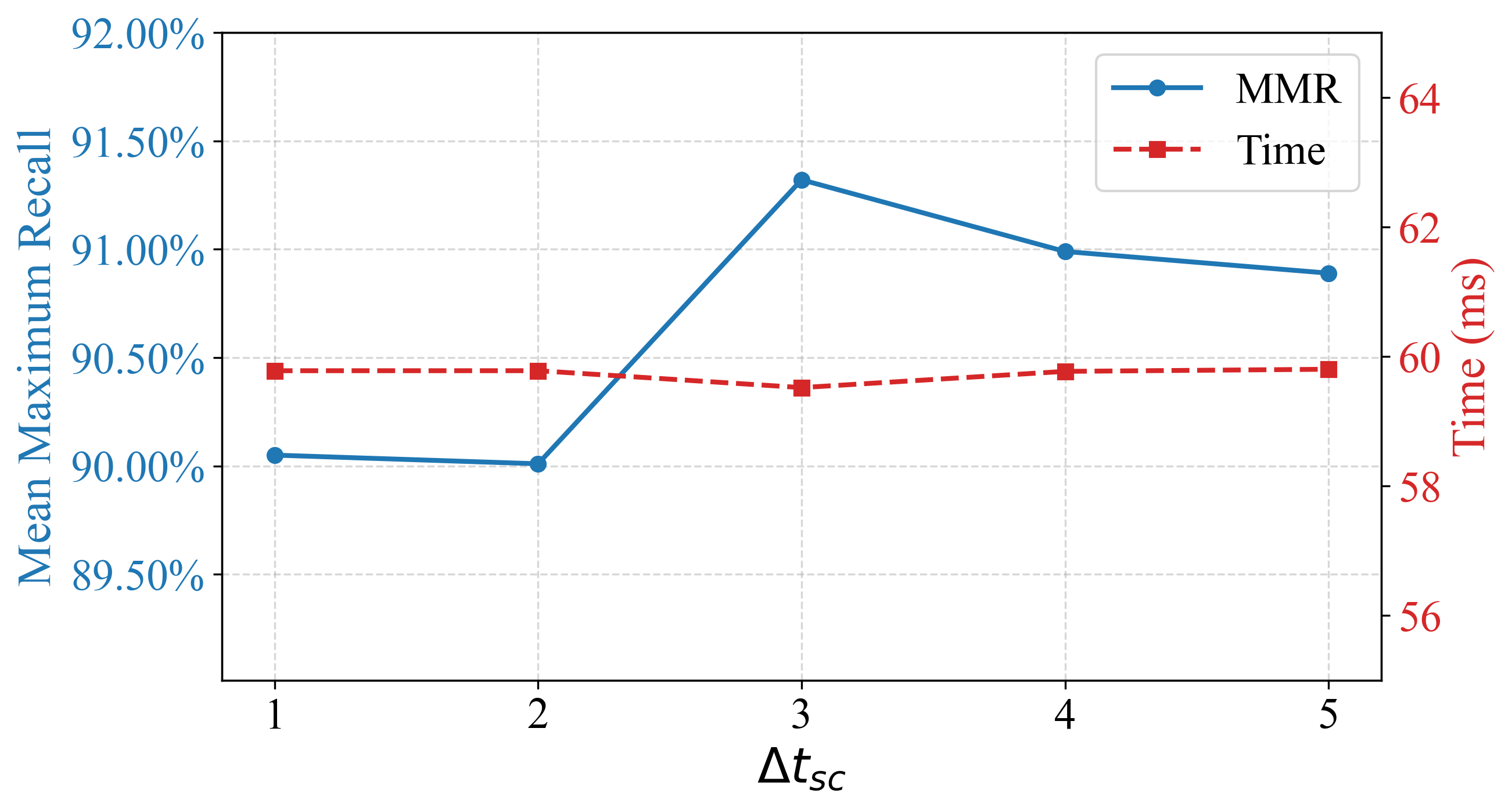}
        \caption{}
        \label{fig:sensitivity_delta_tsc}
    \end{subfigure}
    \hfill
    \begin{subfigure}{0.45\textwidth}
        \centering
        \includegraphics[width=\linewidth]{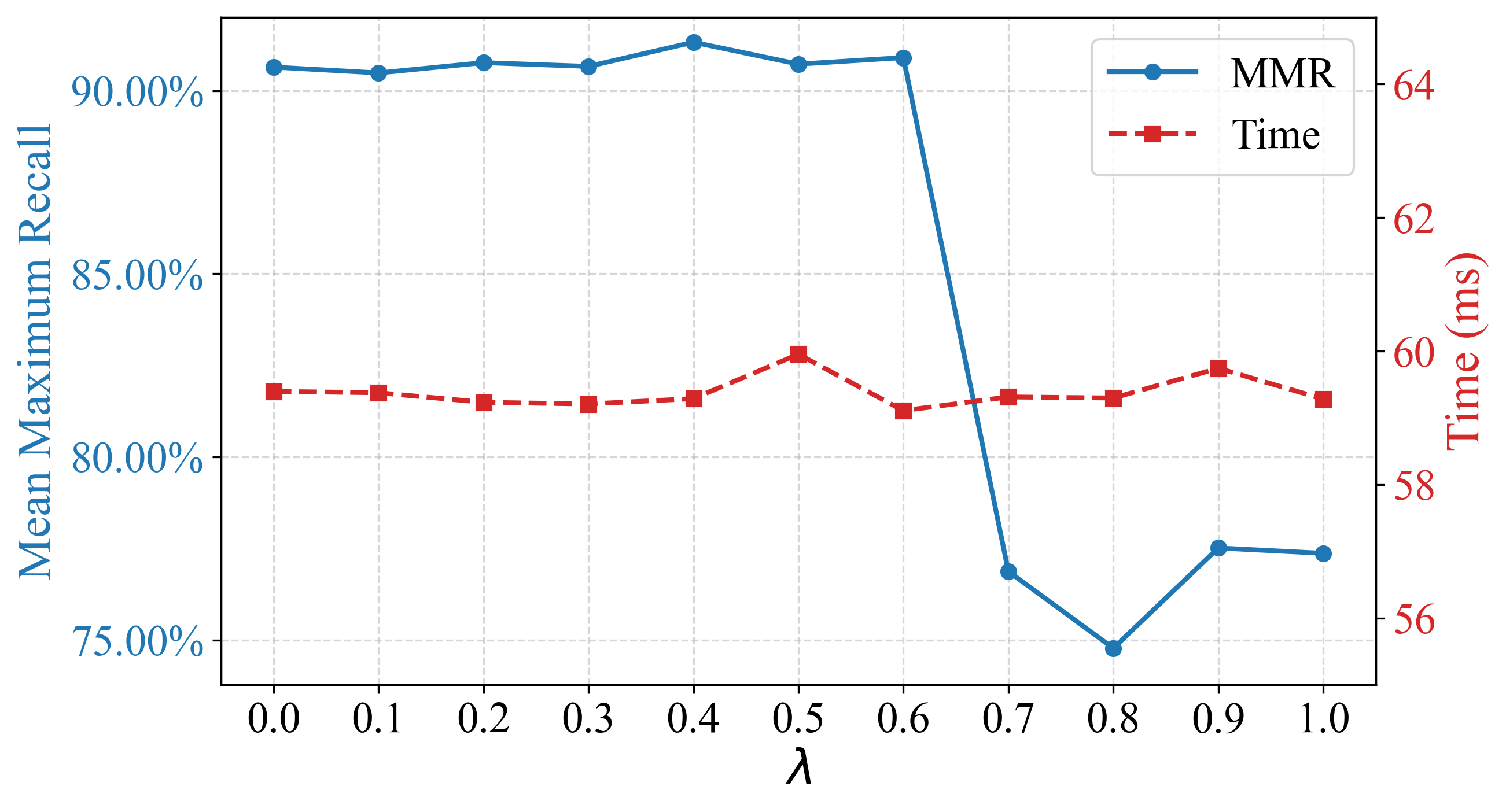}
        \caption{}
        \label{fig:sensitivity_lambda}
    \end{subfigure}
    \caption{Sensitivity analysis diagrams for setting $\Delta t_{sc}$ in Eq.~(\ref{eq:new_scene_condition}) and $\lambda$ in Eq.~(\ref{eq:adaptive_tau}). 
    (a) Sensitivity analysis diagram for $\Delta t_{sc}$. 
    (b) Sensitivity analysis diagram for $\lambda$ in Eq.~(\ref{eq:adaptive_tau}).}
    \label{fig:sensitivity_adaptive}
\end{figure*}

\subsection{The Proposed Adaptive Scene Change Detection Method}
\label{subsec:IV.B}
Different from using a fixed threshold in the previous scene change method~\cite{CH}, in our scene change detection method, two thresholds, namely a minimum temporal interval threshold $\Delta t_{sc}$ allowed and an adaptive scene change (ASC) threshold $\tau_{sc}$, are used to better determine whether $I^{qry}$ is a new scene change image. 
$I^{qry}$ is identified as a new scene change image if it satisfies the following two conditions: 
\begin{equation}
\label{eq:new_scene_condition}
\Delta t(I^{qry}, I^{sc}_p) > \Delta t_{sc}
\quad \text{and} \quad
Sim(I^{qry}, I^{sc}_p) < \tau_{sc},
\end{equation}
\noindent
where $\Delta t(I^{qry}, I^{sc}_p)$ denotes the temporal interval between $I^{qry}$ and $I^{sc}_p$, and the threshold $\Delta t_{sc}$ denotes the minimum temporal interval threshold allowed between two consecutive scene change images for ensuring that scene change detection is performed only after a sufficient temporal interval. 
The threshold $\tau _{sc}$ denotes the ASC threshold which is calculated in an online manner because the similarity distribution fluctuates across different scenes due to illumination conditions, viewpoint changes, and motion blur, causing false scene changes. 
In what follows, we first explain how to set the threshold $\Delta t_{sc}$, and then explain how to obtain the threshold $\tau _{sc}$.

In Eq.~(\ref{eq:new_scene_condition}), if ``$\Delta t(I^{qry}, I^{sc}_p) < \Delta t_{sc}$'', $I^{qry}$ is directly assigned to the $p$-th BSC sequence. 
This prevents redundant scene change detections caused by rapid viewpoint changes, such as corners or turns, where the similarity scores between $I^{sc}_p$ and each of several consecutive query images may drop sharply. 
In Fig.~\ref{fig:sensitivity_adaptive}(a), based on the nine testing datasets, two sensitivity diagrams are provided in terms of mean maximum recall (MMR) and mean time (Time), respectively, with respect to $\Delta t_{sc}$. 
From Fig.~\ref{fig:sensitivity_adaptive}(a), we set ``$\Delta t_{sc} = 3$ (seconds)'' to achieve the highest MMR and lowest Time, leading to the best balance between MMR and Time.

Once $I^{qry}$ satisfies the first condition: $\Delta t(I^{qry}, I^{sc}_p) > \Delta t_{sc},$ the ASC threshold $\tau_{sc}$ is further estimated from the similarity scores accumulated within the temporal interval $\Delta t_{sc}$. 
Let $\mu$ and $\sigma$ denote the mean and standard deviation of the similarity scores within this temporal interval $\Delta t_{sc}$. 
For example, in the dataset ``K02'', considering the 943th image as the query image $I^{qry}$ illustrated in Fig.~\ref{fig:distSimScore}(a),  the latest scene change image of $I^{qry}$, denoted as $I^{sc}_{p}$,  is illustrated in Fig.~\ref{fig:distSimScore}(b) which is the 909th image in K02. Fig.~\ref{fig:distSimScore}(c) illustrates the similarity score distribution of these images within the temporal interval $\Delta t_{sc}$, where the mean and standard deviation of the similarity score distribution are $\mu=0.1035$ and $\sigma=0.0873$.  The ASC threshold $\tau _{sc}$ is expressed as
\begin{equation}
\label{eq:adaptive_tau}
\tau_{sc} = \mu - \lambda \sigma,
\end{equation}
\noindent where in Fig.~\ref{fig:sensitivity_adaptive}(b), two sensitivity diagrams are provided in terms of MMR and Time, respectively, with respect to the parameter $\lambda$. 
From Fig.~\ref{fig:sensitivity_adaptive}(b), we set “$\lambda=0.4$” to achieve a good balance between MMR and Time. After $\tau _{sc}$ in Eq.~(\ref{eq:adaptive_tau}) is estimated, it is used as the ASC threshold to determine whether $I^{qry}$ is a new scene change image. 
Since the similarity score between the query image $I^{qry}$ in Fig.~\ref{fig:distSimScore}(a) and the latest scene change image $I^{sc}_p$ in Fig.~\ref{fig:distSimScore}(b) equals 0.0609 which is less than $\tau _{sc}=0.0685\,(= 0.1035 - 0.4\times 0.0873)$ and $\Delta t(I^{qry},I^{sc}_p )= 3.4\,(= 94.3 - 90.9)$ is greater than  $\Delta t_{sc}$, both conditions in Eq.~\ref{eq:new_scene_condition} are satisfied. As a result, the query image $I^{qry}$ is identified as a new scene change image, denoted as $I^{sc}_{p+1}$.

\begin{table*}[ht]
\centering
\captionsetup{justification=centering, labelsep=newline}
\caption{\textsc{Configuration of the Datasets Used in the Experiments.}}
\renewcommand{\arraystretch}{1.2} 
\setlength{\tabcolsep}{4pt} 
    \begin{tabular}{@{}llcccccc@{}}
        \toprule
        \textbf{Dataset} & \textbf{Description} & \textbf{Image resolution} & \textbf{Number of images} & \textbf{Frame rate (Hz)} & \textbf{Distance (km)} \\
        \midrule
        \multirow{4}{*}{KITTI~\cite{Kitti}} 
            & Seq\# 00 (K00) & 1241 × 376 & 4541 & \multirow{4}{*}{10} & 3.7 \\
            & Seq\# 02 (K02) & 1241 × 376 & 4661 & & 5.0 \\
            & Seq\# 05 (K05) & 1226 × 370 & 2761 & & 2.2 \\
            & Seq\# 06 (K06) & 1226 × 370 & 1101 & & 1.2 \\
        \midrule
        \multirow{3}{*}{St. Lucia~\cite{Stlucia}} 
            
            & 100909 12:10 (St1210) & 640 × 480 & 19251 & \multirow{4}{*}{15} & \multirow{4}{*}{$\sim$ 17.6} &  \\
            & 100909 14:10 (St1410) & 640 × 480 & 20894 & & \\
            & 180809 15:45 (St1545) & 640 × 480 & 21434 & & \\
            & 190809 08:45 (St0845) & 640 × 480 & 21815 & & \\
        \midrule
        City Centre~\cite{Fabmap2008} 
            & (CC) & 640 × 480 & 1237 & 10 & 1.9\\
        \bottomrule
    \end{tabular}
\label{tab:datasets}
\end{table*}

\begin{table*}[ht]
\centering  
\captionsetup{justification=centering, labelsep=newline}
\caption{\textsc{Maximum Recall Rate and Time Performances for Different Values of \emph{k}, in Which Black Bold and Orange Indicate the Best and Second-Best Performances, Respectively.}}
\renewcommand{\arraystretch}{1.4} 
\setlength{\tabcolsep}{6pt} 
    \begin{tabular}{|l|ccccccccc|c|c|}
        \toprule
        \textbf{\emph{k}} & \textbf{K00} & \textbf{K02} & \textbf{K05} & \textbf{K06} & \textbf{St1210} & \textbf{St1410} & \textbf{St1545} & \textbf{St0845} & \textbf{CC} & \textbf{Mean maximum recall (\%)} & \textbf{Time (ms)} \\
        \midrule
        1 & 93.99 & 79.09 & 96.24 & 97.79 & 87.56 & 77.38 & 85.48 & 89.07 & 88.93 & 88.39 & \textbf{52.79} \\
        2 & 97.75 & 80.30 & 97.18 & 98.90 & 90.30 & 82.92 & 89.86 & 92.94 & 88.38 & 90.95 & \orange{59.27} \\
        3 & 97.62 & 80.30 & 96.47 & 99.26 & 90.81 & 83.57 & 89.94 & 93.03 & 91.11 & \textbf{91.35} & 59.52 \\
        4 & 97.12 & 80.61 & 97.41 & 99.26 & 90.90 & 83.41 & 89.94 & 92.85 & 88.57 & 91.12 & 60.36 \\
        5 & 97.37 & 80.91 & 97.65 & 98.90 & 91.09 & 82.88 & 90.19 & 93.28 & 88.75 & \orange{91.22} & 60.48 \\
        \bottomrule
    \end{tabular}
\label{tab:k}
\end{table*}

\section{Our LCD Algorithm}
\label{sec:V}

After presenting the proposed ASC-based approach to determine whether the query image $I^{qry}$ is a new scene change image or belongs to the current BSC sequence, we then present the proposed ASC- and codeword histogram-based (ASCCH-based) method to find the three candidate LCD images of $I^{qry}$.
Finally, a verification process is applied to determine the matched LCD image of $I^{qry}$.

For the query image $I^{qry}$, as depicted in Fig.~\ref{fig:BSC}, the preceding image of $I^{qry}$ is denoted as  $I^{pre}$, i.e., $I^{sc}_{p,n}$, in the current $p$th BSC sequence. 
The $p$th BSC sequence is defined as 
$BSC_p = \{I^{sc}_{p,1},\, I^{sc}_{p,2},\, \ldots,\, I^{sc}_{p,n}\}$, where $I^{sc}_{p,1}$ corresponds to the scene change image $I^{sc}_p$. 
Based on the $p$th BSC sequence $BSC_p$, its normalized codeword histogram is expressed as 
\begin{equation}
H^{norm}(BSC_p)(q) = \frac{1}{n}\, H(BSC_p)(q).
\label{eq:BSCHnorm}
\end{equation}
\noindent with $H(BSC_p)(q) = \sum_{i=1}^{n} H(I^{sc}_{p,i})(q), \, 0 \le q \le \mathrm{Max}$, where the symbol ``$\mathrm{Max}$'' is the maximum codeword index in $B^{dual}$, and  $H(I^{sc}_{p,i})(q)$ denotes the frequency of codeword index $q$. 
The normalized codeword histogram of $BSC_p$ in Eq.~(\ref{eq:BSCHnorm}) can be viewed as a descriptor that captures the average codeword distribution within $BSC_p$. 
Applying Eq.~(\ref{eq:BSCHnorm}) to all detected BSC sequences yields the set of normalized histograms 
$\{H^{norm}(BSC_1), H^{norm}(BSC_2), \ldots, H^{norm}(BSC_p)\}$,\,which serves as the basis of the subsequent ASCCH-based method to find the three candidate LCD images.

Since the preceding image of $I^{qry}$, $I^{pre}$, is typically highly similar to $I^{qry}$, the historical BSC sequence containing the image with the highest ASMK similarity to $I^{pre}$ is retained as an additional candidate BSC sequence, denoted as $BSC_{\#}$. 
To reduce false LCD detections caused by the strong visual similarity between $I^{qry}$ and recently captured images, the last two BSC sequences are excluded from consideration. 
For $I^{qry}$, we consider the earlier $(p-2)$ BSC sequences, and among the available $(p-2)$ BSC sequences, the top-$k$ sequences most similar to $I^{qry}$ are identified by computing the Bhattacharyya distance~\cite{Bhattacharyya1943measure} between $H(I^{qry})$ and each normalized histogram $H^{norm}(BSC_i)$:
\begin{equation}
\label{eqa:bhattacharyya}
\begin{split}
    & D_B(H(I^{qry}), H^{norm}(BSC_i)) = \\
    & -\ln\left( \sum_{q=0}^{\mathrm{Max}} \sqrt{H(I^{qry})(q)\, H^{norm}(BSC_i)(q)} \right).
\end{split}
\end{equation}
{\raggedright
For $I^{qry}$, the top-$k$ BSC sequences with the smallest distances are selected and denoted as
$\{BSC_{i_1}, BSC_{i_2}, \ldots, BSC_{i_k}\}$. Consequently, we consider the $(k+1)$ candidate BSC sequence set $\{BSC_{\#}, BSC_{i_1}, BSC_{i_2}, \ldots, BSC_{i_k}\}$,\,and then for each image contained in these candidate BSC sequences, the ASMK similarity to the query image $I^{qry}$ is computed.}
Among all calculated similarity scores, the three images with the highest scores are selected as the three candidate LCD images, denoted as $I^{cand}_1$, $I^{cand}_2$, and $I^{cand}_3$.
For $I^{qry}$, the pairs $(I^{qry}, I^{cand}_1)$, $(I^{qry}, I^{cand}_2)$, and $(I^{qry}, I^{cand}_3)$ thus constitute the three candidate LCD images of $I^{qry}$.

Based on the three candidate LCD images, i.e., $I^{cand}_1$, $I^{cand}_2$, and $I^{cand}_3$, a subsequent geometric and temporal verification step is required to report the final LCD result of $I^{qry}$. 
To this end, we apply the SVM-based verification process, which consists of an SVM-based outlier removal module~\cite{CH} including the orientation- and length-based classifiers, and a temporal consistency verification strategy~\cite{Ma2023LPMGC}, to determine the final LCD result of $I^{qry}$. 
The source code of the adopted verification process is available in~\cite{CH}. 
Since the adopted verification process serves only as a complementary component in our LCD algorithm and is not part of our main contribution, we omit its details due to space limitations.
\vskip 10pt
In the next section, comprehensive experimental data demonstrate that our LCD algorithm achieves the best LCD accuracy and the lowest runtime relative to the eleven state-of-the-art methods. 
In addition, due to employing the DINOv2 feature vectors into our PH-based dual-codebook design, the accuracy advantage in detecting loop closure under large viewpoint changes is also illustrated relative to the three currently published methods~\cite{Ma2023LPMGC, ZHANG2024LSGDDN-LCD, CH}. 

\section{Experimental Results}
\label{sec:VI}
Based on the three public used datasets: KITTI~\cite{Kitti}, St.~Lucia~\cite{Stlucia}, and City Centre~\cite{Fabmap2008}, we compare the accuracy and runtime of our algorithm with the eleven state-of-the-art methods: BBW~\cite{Bampis2018}, iBoW-LCD~\cite{Garcia2018}, GSOM~\cite{Kazmi2019}, BoTW~\cite{Tsintotas2021BoTW}, ESA-VLAD~\cite{Xu2021ESA-VLAD}, FILD++~\cite{An2022FILD++}, HNSW-LMSC~\cite{Zhang2022LMSC}, IASMK-LPMGC~\cite{Ma2023LPMGC}, PATCH-SALIENCY~\cite{JIN2023PatchLevel}, LSGD~\cite{ZHANG2024LSGDDN-LCD}, and DC-SC-SVM~\cite{CH}.
The nine testing video datasets used are: K00, K02, K05, and K06 from KITTI; St1210, St1410, St1545, and St0845 from St.~Lucia; one sequence from City Centre. 
Here, the accuracy is measured by maximum recall achieved at 100\% precision and the runtime is measured in milliseconds (ms). The comprehensive experimental data demonstrate that on average, our algorithm achieves the highest accuracy and the lowest runtime compared with all comparative methods.

\subsection{Experimental Settings}
\label{subsec:VI.A}

\subsubsection{Dataset description}
\label{subsubsec:VI.A.1}
Table~\ref{tab:datasets} summarizes the configurations of the nine testing video datasets, which span diverse and challenging conditions such as illumination changes, dynamic objects, and repetitive textures including sky, ground, and untextured walls.
The KITTI~\cite{Kitti} and St. Lucia~\cite{Stlucia} datasets are recorded using vehicle-mounted cameras, while the City Centre (CC) dataset~\cite{Fabmap2008} is captured by a wheeled robot. To mitigate excessive frame redundancy, the St. Lucia sequences are downsampled to 3~Hz. 
For the CC dataset, only left-camera images are utilized. 
In Table~\ref{tab:datasets}, “Distance” indicates the actual distance (in km) covered in the corresponding video segment. 
For example, for video segment Seq\#~00 (K00), the distance is 3.7 km.

\begin{table*}
\centering
\captionsetup{justification=centering, labelsep=newline}
\caption{\textsc{In Terms of Maximum Recall Rate at 100\% Precision, The Accuracy Comparison in Which Black Bold and Orange Indicate the Best and Second-Best Accuracies, Respectively.}}
\renewcommand{\arraystretch}{1.5} 
\setlength{\tabcolsep}{10pt} 
    \begin{tabular}{|l|ccccccccc|c|}
    \toprule
    \textbf{Method} & \textbf{K00} & \textbf{K02} & \textbf{K05} & \textbf{K06} & \textbf{St1210} & \textbf{St1410} & \textbf{St1545} & \textbf{St0845}  & \textbf{CC} & \textbf{Mean} \\ 
    \midrule
    BBW~\cite{Bampis2018} & 89.47 & 71.96 & 87.71 & 80.15 & 60.93 & 23.06 & 49.79 & 56.69 & 49.63 & 63.27\\ 
    \hline
    iBoW-LCD~\cite{Garcia2018}               & 76.5 & 72.22 & 53.07 & 95.53 & 70.02 & 68.06 & 87.5 & 59.36 & 82.03 & 73.81 \\ 
    \hline
    GSOM~\cite{Kazmi2019}   & 90.39 & 79.49 & 81.41 & 97.39 & 80.06 & 58.1 & 72.55 & 80.13 & 75.58 & 76.72\\
    \hline
    BoTW~\cite{Tsintotas2021BoTW}        & 93.78 & 78.5 & 94.46 & 96.69 & 76.52 & 51.79 & 65.11 & 78.13 & 36.3 & 74.59 \\
    \hline
    ESA-VLAD~\cite{Xu2021ESA-VLAD}           & \orange{97.46} & 79.94 & - & \orange{98.90} & 89.14 & 79.59 & 88.47 & 92.94 & 90.31 & N/A \\
    \hline
    FILD++~\cite{An2022FILD++}               & 94.92 & 73.52 & 95.42 & 98.16 & 83.39 & 66.41 & 81.36 & 87.86 & 90.01 & 85.67 \\
    \hline
    HNSW-LMSC~\cite{Zhang2022LMSC} & 94.29 & \textbf{80.37} & 91.57 & - & - & 80.39 & 88.47 & - & - & N/A \\
    \hline
    IASMK-LPMGC~\cite{Ma2023LPMGC}              & \orange{97.46} & 80.01 & 95.57 & \orange{98.90} & 90.21 & 80.63 & 88.9 & \orange{93.21} & 88.45 & 90.37 \\
    \hline
    PATCH-SALIENCY~\cite{JIN2023PatchLevel} & 95.61 & 77.26 & 96.02 & 98.16 & 87.36 & 78.07 & 89.39 & 90.94 & \textbf{91.32} & 89.34\\
    \hline    
    LSGD~\cite{ZHANG2024LSGDDN-LCD} & 85.03 & 71.03 & 73.28 & 90.81 & 50.77 & 40.62 & 50.46 & 62.07 & 37.75 & 62.42\\
    \hline
    DC-SC-SVM~\cite{CH} & 96.07 & 78.5 & \orange{96.45} & \orange{98.90} & \orange{90.77} & \orange{83.45} & \orange{89.44} & \textbf{93.37} & 90.74 & \orange{90.85}\\
    \hline  
    Ours & \textbf{97.62} & \orange{80.30} & \textbf{96.47} & \textbf{99.26} & \textbf{90.81} & \textbf{83.57} & \textbf{89.94} & 93.03 & \orange{91.11} & \textbf{91.35} \\
    \bottomrule
    \end{tabular}
\label{tab:maxrecall1}
\begin{flushleft}
\textbf{ Note.} ``N/A'' indicates that some dataset results are not available for the corresponding method, and the mean is omitted to ensure fairness.
\end{flushleft}
\end{table*}

\subsubsection{Ground truth LCD matrix}
\label{subsubsec:VI.A.2}

Evaluating LCD performance requires a ground truth matrix that indicates whether each image pair corresponds to a true loop closure. 
In general, such a matrix can be constructed from GPS information. 
However, relying only on GPS-based distance thresholds may lead to inaccurate labels, since two images may still share highly similar visual content even when the corresponding positions slightly exceed the predefined distance constraint. 
To address this issue, consistent with the strategy in~\cite{An2022FILD++} proposed by An \textit{et al.}, we use a refined ground truth matrix in which candidate image pairs are first selected within a 40-meter range according to the GPS information and are then further manually verified. 
In addition, following the relaxed identification criterion used in~\cite{Ma2023LPMGC}, a detected loop closure is still regarded as a true positive if it occurs within ten neighboring frames of the annotated ground truth loop closure.

\subsubsection{Parameter setting}
\label{subsubsec:VI.A.3}

For comparison fairness, images in the KITTI dataset are resized whenever the longer side exceeds 1024 pixels while preserving the aspect ratio, resulting in 1606 DINOv2 feature vectors per image. 
In contrast, for the City Centre dataset and St Lucia datasets, the test images are not resized, resulting in 1530 DINOv2 feature vectors per image.

For searching the candidate LCD images of $I^{qry}$, our ASCCH-based search method selects the top-$k$ most relevant BSC sequences according to histogram similarity. 
To preserve temporal continuity, the historical BSC sequence containing the image most similar to the immediate predecessor image of $I^{qry}$ is also included. 
Thus, $(k + 1)$ candidate BSC sequences are considered for each query image. 
In our experiments, $k = 3$ provides the best trade-off between mean maximum recall and runtime, resulting in four candidate BSC sequences. The quantitative comparison under different values of $k$ is reported in Table~\ref{tab:k}.

\subsection{LCD Accuracy and Runtime Comparison}
\label{subsec:VI.B}

\subsubsection{Accuracy metrics used}
\label{subsubsec:VI.B.1}

To quantitatively evaluate the LCD accuracy, we adopt the maximum recall achieved at 100\% precision as the accuracy indicator. 
Therefore, Precision and Recall are first defined. 
Precision measures the reliability of detected loop closures and is defined as
\begin{equation}
\label{eq:precision}
\text{Precision} = \frac{\text{TP}}{\text{TP} + \text{FP}}
\end{equation}
where TP (true positives) denotes the number of correctly detected loop closures, and FP (false positives) represents the number of incorrect detections. 
Recall measures the completeness of loop closure detection and is defined as
\begin{equation}
\label{eq:recall}
\text{Recall} = \frac{\text{TP}}{\text{TP} + \text{FN}}
\end{equation}
where FN (false negatives) denotes the number of correct detections that the LCD method fails to identify.

As the LCD accuracy indicator, the maximum recall achieved at 100\% precision reflects the highest achievable recall when all false positives are eliminated, and thus directly characterizes the discriminative capability of the LCD method under strict correctness constraints.

\begin{figure}
    \centering
    \includegraphics[width=0.9\linewidth]{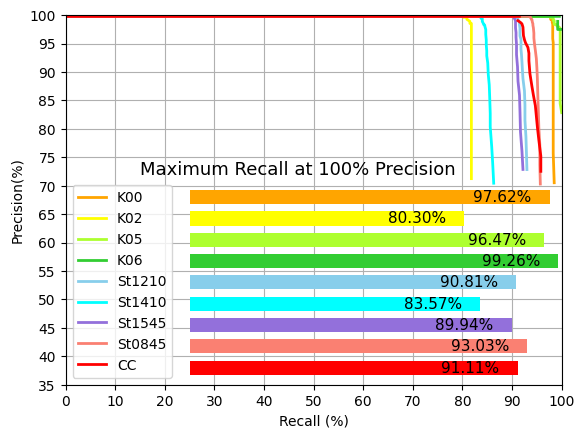}
    \caption{Precision-Recall curves of our algorithm across the nine datasets.}
    \label{fig:P-R_curve}
\end{figure}

\begin{figure*}[t]
    \centering

    \begin{subfigure}[b]{0.22\textwidth}
        \centering
        \includegraphics[width=\linewidth]{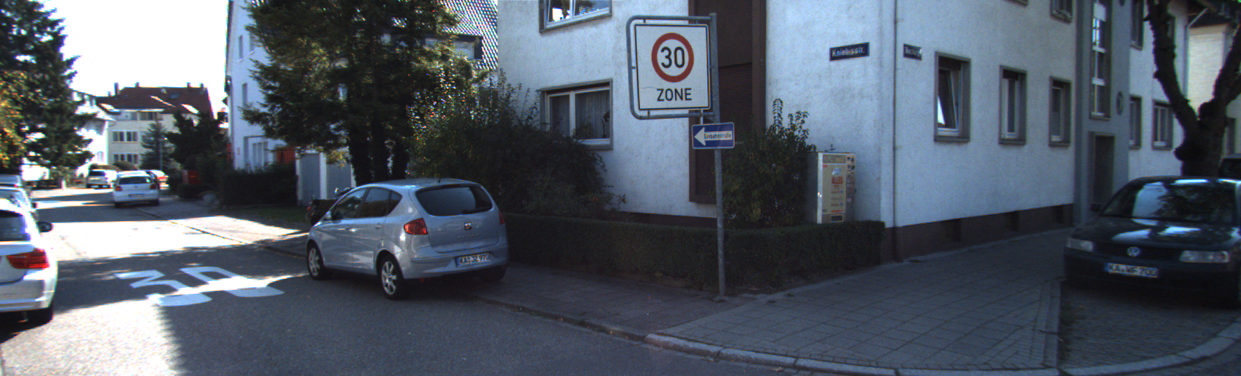}
        \caption{}
    \end{subfigure}

    \vspace{0.8em}

    \begin{subfigure}[b]{0.22\textwidth}
        \centering
        \includegraphics[width=\linewidth]{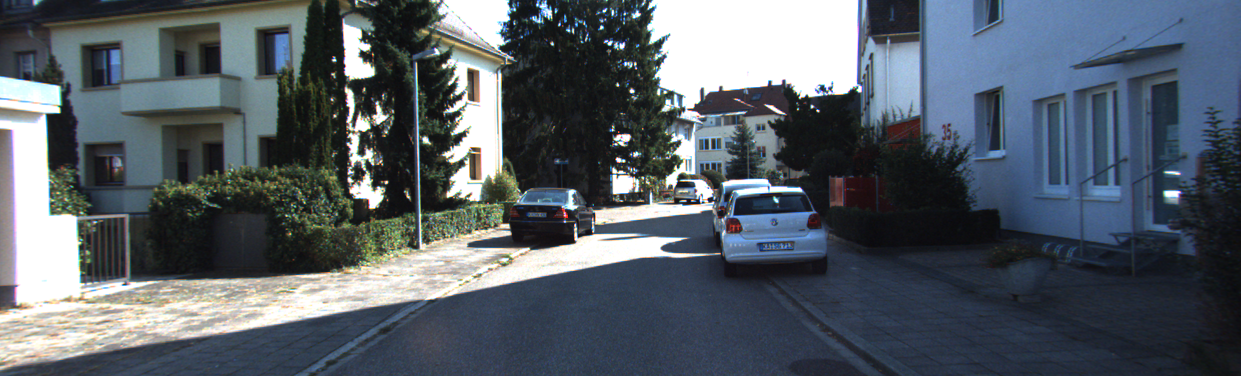}
        \caption{}
    \end{subfigure}
    \hfill
    \begin{subfigure}[b]{0.22\textwidth}
        \centering
        \includegraphics[width=\linewidth]{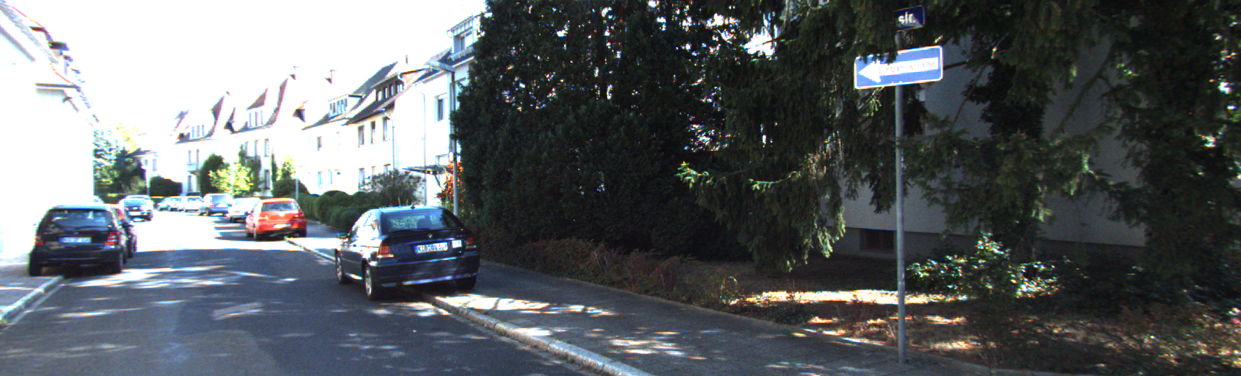}
        \caption{}
    \end{subfigure}
    \hfill
    \begin{subfigure}[b]{0.22\textwidth}
        \centering
        \includegraphics[width=\linewidth]{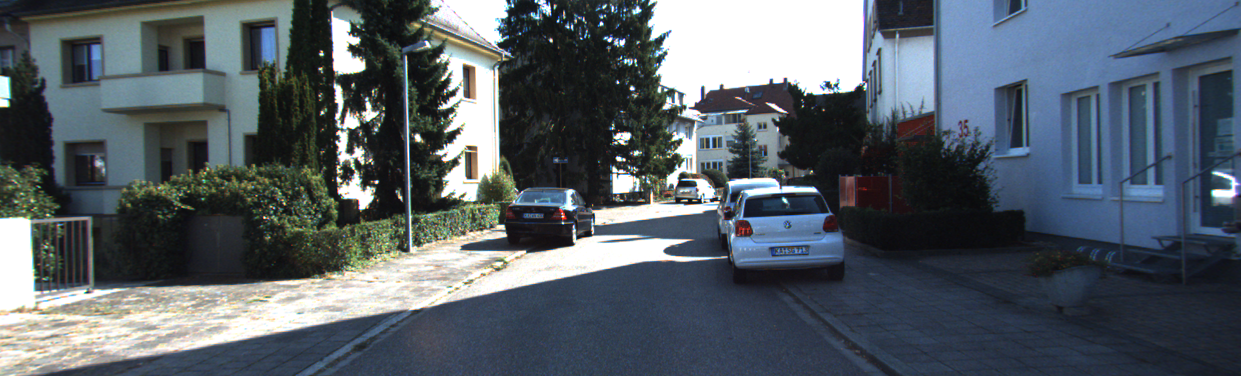}
        \caption{}
    \end{subfigure}
    \hfill
    \begin{subfigure}[b]{0.22\textwidth}
        \centering
        \includegraphics[width=\linewidth]{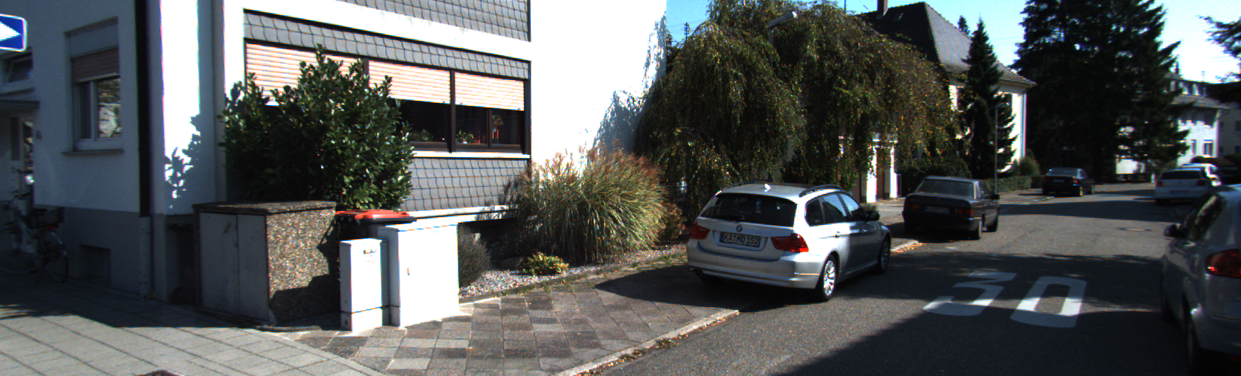}
        \caption{}
    \end{subfigure}

    \caption{ 
    The accuracy merit of our algorithm under a large viewpoint change.
    The top image is the query image, while the bottom images are the LCD results obtained by different methods.
    (a) Query image.
    (b) Result obtained by IASMK-LPMGC.
    (c) Result obtained by LSGD.
    (d) Result obtained by DC-SC-SVM.
    (e) Result obtained by our algorithm.}
    
    \label{fig:qualitative_comparison}
\end{figure*}

\subsubsection{Accuracy merit and limitation of our algorithm}
\label{subsubsec:VI.B.2}

\paragraph{Accuracy merit of our algorithm}
\label{para:VI.B.2.a}

To provide a more comprehensive evaluation of our LCD performance across different operating points, the complete Precision-Recall (P-R) curves for all nine datasets are shown in Fig.~\ref{fig:P-R_curve}. 
Each P-R curve is generated by varying the acceptance threshold. 
The maximum recall values at 100\% precision range from 80.30\% to 99.26\%, corresponding to the K02 and K06 datasets, respectively. 
From these curves, it can be observed that the recall achieved at 100\% precision is close to the highest recall obtained for each dataset.
The K02 dataset poses a significant challenge due to video segments captured from opposing directions, whereas K06 represents a relatively simpler scenario, primarily consisting of a looped trajectory.

The LCD accuracy comparison of all considered methods is tabulated in Table~\ref{tab:maxrecall1}. Specifically, the accuracy results for BBW, iBoW-LCD, and FILD++ are cited from~\cite{An2022FILD++}. The results for GSOM, ESA-VLAD, HNSW-LMSC, and PATCH-SALIENCY are adopted from their respective original publications. The result for BoTW is obtained from the re-implementation reported in IASMK-LPMGC. Finally, the accuracy results for IASMK-LPMGC, LSGD, and DC-SC-SVM are reproduced using their publicly available codes.

From Table~\ref{tab:maxrecall1}, we observe that our algorithm achieves the best LCD accuracy on six datasets (K00, K05, K06, St1210, St1410, and St1545) and ranks second on the K02 and CC datasets. The HNSW-LMSC, PATCH-SALIENCY, and DC-SC-SVM methods achieve the best accuracy on K02, CC, and St0845, respectively. 
As listed in the last column of Table~\ref{tab:maxrecall1}, our algorithm achieves the highest mean maximum recall 91.35\%, outperforming the two currently published methods: DC-SC-SVM and IASMK-LPMGC. This confirms that the proposed LCD algorithm offers the best overall robustness and generalization capability across diverse and challenging scenarios.

\paragraph{Accuracy merit of our algorithm under large viewpoint changes}
\label{para:VI.B.2.b}

Fig.~\ref{fig:qualitative_comparison}(a) shows a query image that is actually a loop closure image, since the vehicle revisits the same place.
For IASMK-LPMGC, LSGD, DC-SC-SVM, and our algorithm, the most matched candidate images are shown in Fig.~\ref{fig:qualitative_comparison}(b), Fig.~\ref{fig:qualitative_comparison}(c), Fig.~\ref{fig:qualitative_comparison}(d), and Fig.~\ref{fig:qualitative_comparison}(e), respectively.
According to the  LCD results allowable in the ground truth LCD matrix and the fact: the query image is actually a loop closure image, these results in Figs.~\ref{fig:qualitative_comparison}(b)-(d)  are regarded as false negatives.
By contrast, the reported  LCD result in Fig.~\ref{fig:qualitative_comparison}(e) using our algorithm is a true positive. 
The above discussion for Fig.~\ref{fig:qualitative_comparison}
reveals the accuracy merit of our algorithm under a large viewpoint change.

\paragraph{Limitation of our algorithm under opposite image capture directions}
\label{para:VI.B.2.c}

\begin{figure}[htbp]
    \centering
    \includegraphics[width=0.99\linewidth, height=6cm]{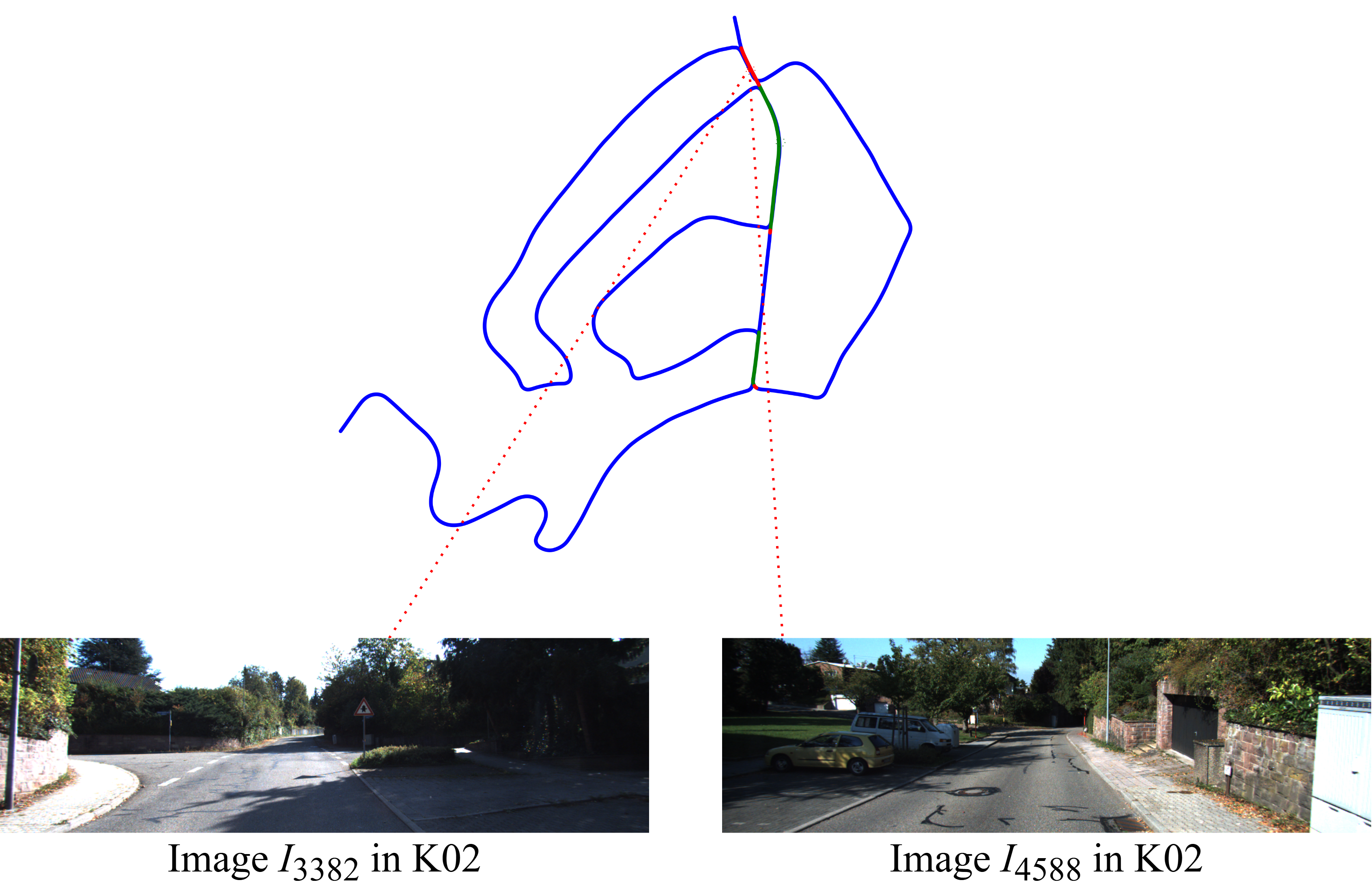}
    \caption{The accuracy limitation of our algorithm under an opposite image capture direction.
    }
\label{fig:trajectory}
\end{figure}

For the query image $I_{4588}$, using our algorithm, after completing the verification process, the most matched image of the query image is $I_{3358}$.
However, according to the  LCD results allowable in the ground truth LCD matrix and the fact: the query image is actually a loop closure image, the image $I_{3358}$ is regarded as a false negative due to an opposite image capture direction. 
The above discussion for Fig.~\ref{fig:trajectory} reveals the accuracy limitation of our algorithm under an opposite image capture direction.

\begin{table}
\centering  
\captionsetup{justification=centering, labelsep=newline}
\caption{\textsc{Time Comparison for each Task and all Tasks Among IASMK-LPMGC, LSGD, and DC-SC-SVM, and OURS.}}
\renewcommand{\arraystretch}{1.4} 
\setlength{\tabcolsep}{6pt} 
    \begin{tabular}{|p{2.1cm}|>{\centering\arraybackslash}p{1.3cm}|>{\centering\arraybackslash}p{1.3cm}|>{\centering\arraybackslash}p{1.3cm}|>{\centering\arraybackslash}p{0.85cm}|}
        \toprule
        \textbf{Method} & \textbf{Feature extraction} & \textbf{Search candidate LCD images} & \textbf{Verification} & \textbf{Total} \\
        \midrule
        \textbf{IASMK-LPMGC} & 20.62 & 11.27 & 55.16 & 87.05 \\
        \textbf{LSGD} & 81.10 & 64.66 & - & 144.76 \\
        \textbf{DC-SC-SVM} & 21.48 & 2.29 & 36.08 & 59.85 \\
        \textbf{Ours} & 25.19 & 1.33 & 32.68 & 59.20 \\ 
        \bottomrule
    \end{tabular}
\label{tab:mean_time}
\end{table}

\begin{figure*}[t]
\centering
    \begin{subfigure}[b]{0.45\textwidth}
        \centering
        \includegraphics[width=\linewidth]{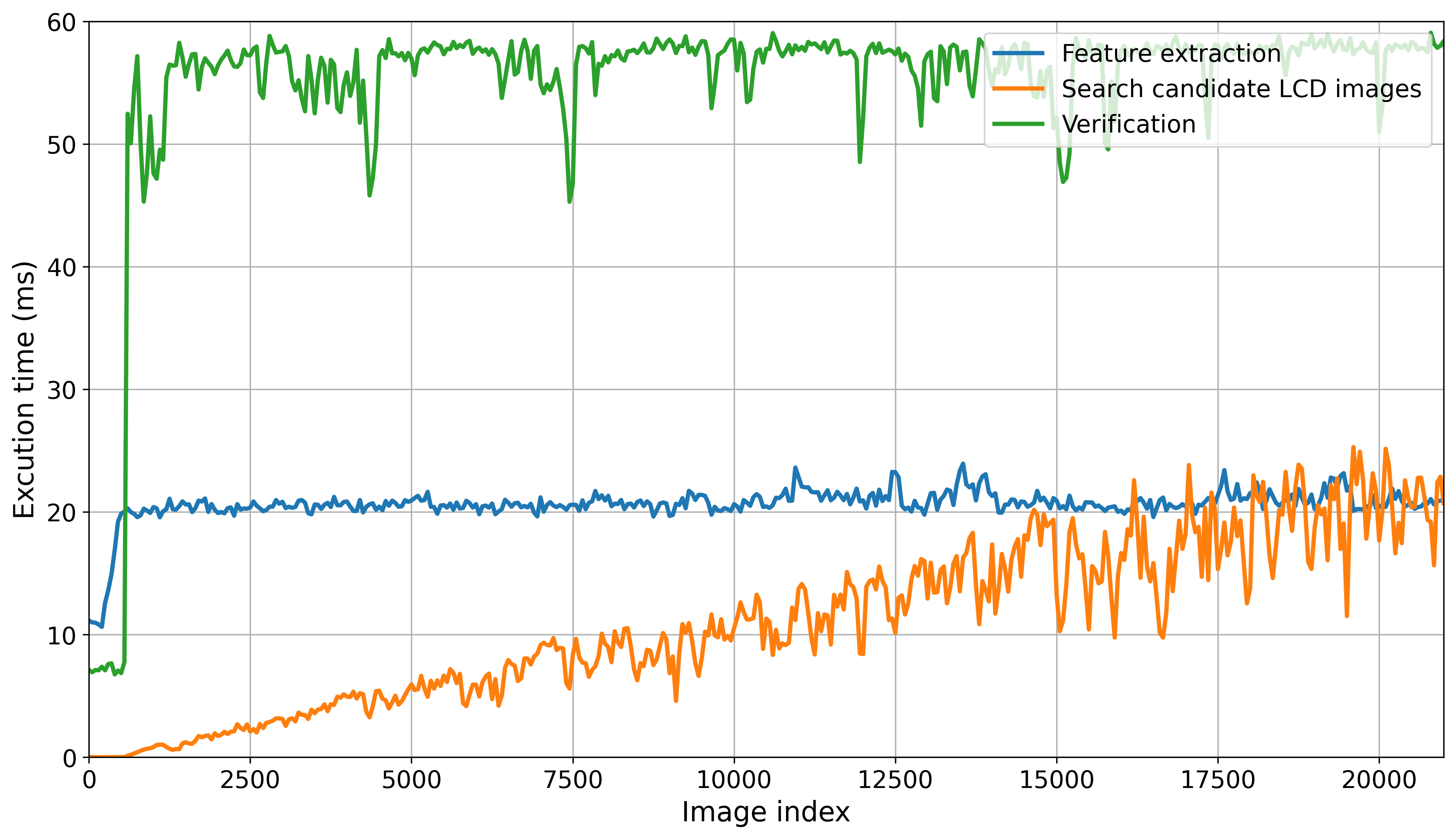}
        \caption{}
    \end{subfigure}
    \hfill
    \begin{subfigure}[b]{0.45\textwidth}
        \centering
        \includegraphics[width=\linewidth]{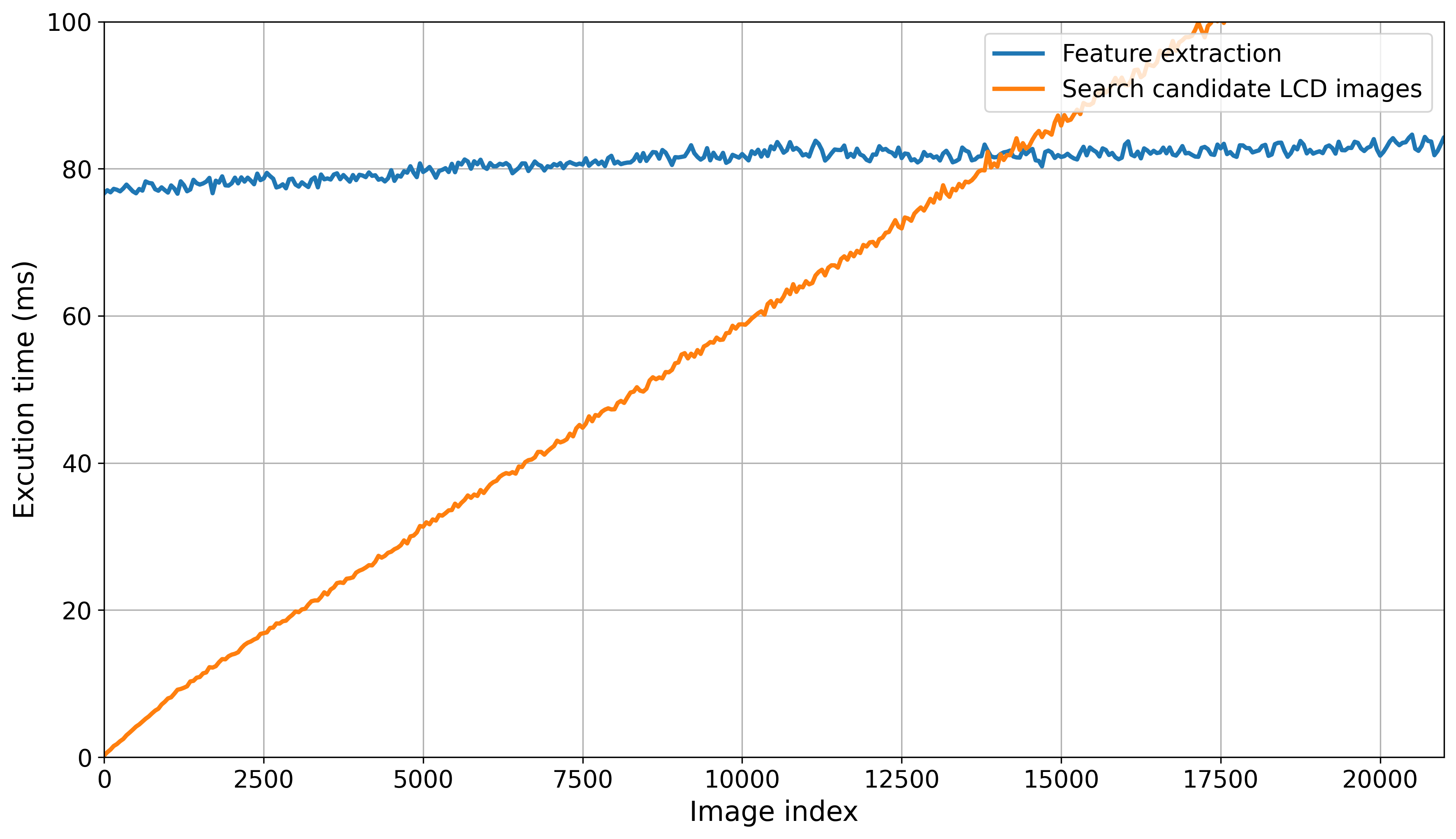}
        \caption{}
    \end{subfigure}

    \vspace{0.8em}

    \begin{subfigure}[b]{0.45\textwidth}
        \centering
        \includegraphics[width=\linewidth]{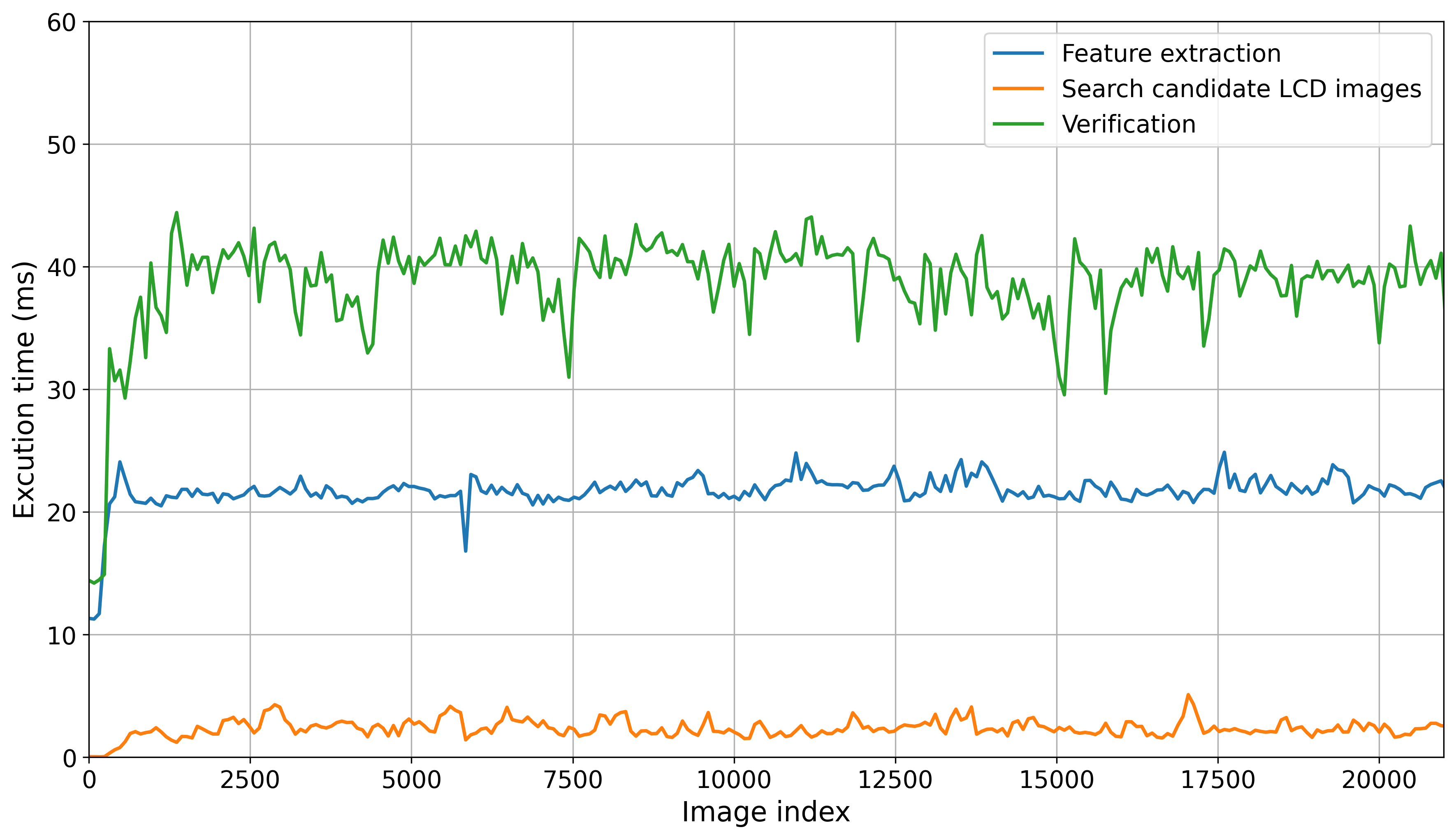}
        \caption{}
    \end{subfigure}
    \hfill
    \begin{subfigure}[b]{0.45\textwidth}
        \centering
        \includegraphics[width=\linewidth]{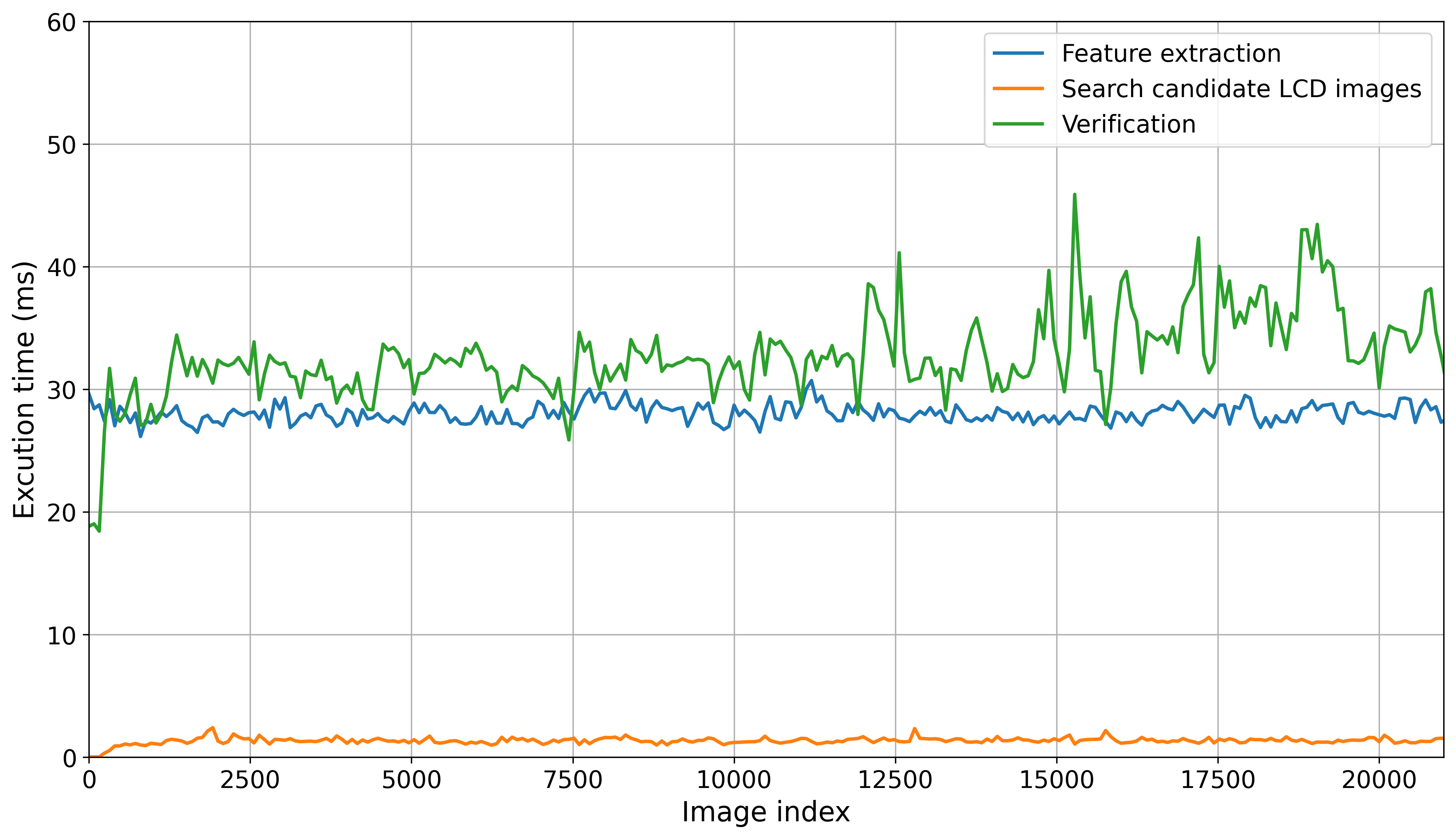}
        \caption{}
    \end{subfigure}

    \caption{Runtime (ms) comparison among IASMK-LPMGC, LSGD, DC-SC-SVM, and our algorithm. (a) For IASMK-LPMGC. (b) For LSGD. (c) For DC-SC-SVM. (d) For Ours.}
    \label{fig:time_comparison}
\end{figure*}

\subsubsection{Runtime merit of our algorithm}
\label{subsubsec:VI.B.3}

To evaluate the runtime merit of our LCD algorithm ``Ours'' in comparison with IASMK-LPMGC~\cite{Ma2023LPMGC}, LSGD~\cite{ZHANG2024LSGDDN-LCD}, and DC-SC-SVM~\cite{CH} , whose codes are available, the longest video ``St0845'' with 21,815 images in the St. Lucia dataset is used. 
For IASMK-LPMGC, LSGD, DC-SC-SVM, and Ours, the runtimes of each query image required in the feature extraction task, the search task for finding candidate LCD images, and the verification process are demonstrated in Fig.~\ref{fig:time_comparison}(a), Fig.~\ref{fig:time_comparison}(b), Fig.~\ref{fig:time_comparison}(c), and Fig.~\ref{fig:time_comparison}(d), respectively. 
For each query in each considered method, the average runtime for each task and the total runtime are listed in Table~\ref{tab:mean_time}. 
Here, for comparison fairness, the four considered methods are executed on the same machine equipped with an Intel(R) Core(TM) i9-14900K CPU @ 3.20 GHz, 64 GB RAM, and the NVIDIA GeForce RTX 4090 GPU.

Table~\ref{tab:mean_time} compares the average runtime of each task and the total runtime among the four methods. 
Specifically, our algorithm achieves the shortest runtime in the candidate search and verification tasks, requiring only 1.33 ms and 32.68 ms, respectively. 
This indicates that the proposed search strategy can efficiently find the candidate LCD images, while the verification process also maintains low computational cost. 
For feature extraction, IASMK-LPMGC achieves the shortest runtime of 20.62 ms, which is slightly faster than our method. 
Overall, our algorithm achieves the fastest total runtime of 59.20 ms among the four methods, followed by DC-SC-SVM with 59.85 ms, IASMK-LPMGC with 87.05 ms, and LSGD with 144.76 ms. 
Notably, although LSGD does not include a verification task, it still has the largest total runtime due to its time-consuming feature extraction and candidate search tasks.

\subsection{Ablation Study}
\label{subsec:VI.C}


To validate the effectiveness of the proposed two components: the PH-based dual-codebook design, abbreviated as PH-based dual-codebook, and the ASCCH-based codeword search method, abbreviated as ASCCH, Table~\ref{tab:ablation} lists results in the ablation study.
 
For the first combination, the baseline method corresponds to the method using the DINOv2-based dual-codebook (without the pyramid representation) and the static scene change detection method  in~\cite{CH}.
For this combination, the mean maximum recall is 90.87\% and the average runtime is 71.86 ms. 

For the second combination, in which the PH-based dual-codebook and the static scene change detection method  in~\cite{CH} are used, the mean maximum recall is still 90.87\% and the average runtime is reduced to 61.98 ms due to the inclusion of the pyramid representation. 

For the third combination, in which the DINOv2-based dual-codebook (without the pyramid representation) and ASCCH-based codeword search method are used, the mean maximum recall is improved to 91.35\% and the average runtime is slightly reduced to 71.39 ms relative to the baseline method due to the use of ASCCH. 

For the fourth combination, in which the PH-based dual-codebook and the ASCCH-based codeword search method are used, the mean maximum recall is improved to 91.35\% and the average runtime is reduced to 59.20 ms relative to the baseline method.

\begin{table}[t]
\centering
\captionsetup{justification=centering, labelsep=newline}
\caption{\textsc{The Ablation Study of Our LCD Algorithm.}}
\renewcommand{\arraystretch}{1.25}
\setlength{\tabcolsep}{5pt}

\begin{tabular}{|c|c|c|c|c|}
\hline
\textbf{} &
\makecell{\textbf{PH-based}\\\textbf{dual-codebook}} &
\textbf{ASCCH} &
\makecell{\textbf{Mean maximum}\\\textbf{recall (\%)}} &
\textbf{Time (ms)} \\
\hline
1 & \ding{55} & \ding{55} & 90.87 & 71.86 \\
\hline
2 & \ding{51} & \ding{55} & 90.87 & 61.98 \\
\hline
3 & \ding{55} & \ding{51} & 91.35 & 71.39 \\
\hline
4 & \ding{51} & \ding{51} & 91.35 & 59.20 \\
\hline
\end{tabular}

\label{tab:ablation}
\end{table}

\section{Conclusions}
\label{sec:VII}

The proposed LCD algorithm has been presented.
In the proposed algorithm, there are three novelties:
(1) the PH-based dual-codebook design, (2) the ASCCH-based search method, and (3) the DINOv2 feature vector consideration in the PH-based dual-codebook.
The first novelty leads to a runtime reduction effect; the second novelty leads to accuracy improvement, and the third novelty leads to accuracy improvement under large viewpoint changes. Comprehensive experimental data and the ablation study have confirm the accuracy and runtime merits of our algorithm relative to the eleven state-of-the-art methods, making it suitable for practical long-term SLAM applications.

In future work, we will focus on improving the accuracy of the proposed algorithm under opposite image capture directions.

\appendices

\section{Proof of the Monotonic Distance Inequalities in Eq.~(\ref{eq:distance_chain})}
\label{appendix.proof}

Let $\mathbf{x} = (x_1,x_2,\ldots,x_n)^\top$ and $\mathbf{u}
= (1,1,\ldots,1)^\top $ denote two n-D vectors. 
It yields $\mathbf{u}^\top \cdot \mathbf{x} = ||\mathbf{u}||\cdot||\mathbf{x}||\cos \theta$ where $\cdot$ denotes the inner product operator and $\theta$ denotes the angle between the vector $\mathbf{x}$ and the vector $\mathbf{u}$. 
Furthermore, it yields $\mathbf{u}^\top \cdot \mathbf{x} \leq ||\mathbf{u}||\cdot||\mathbf{x}||$, and then we have $\left(\sum_{k=1}^{n}x_k\right)^2 \le n\sum_{k=1}^{n}x_k^2$, leading to the following inequality:

\begin{equation}
n(\bar{x})^2
\le
\sum_{k=1}^{n}x_k^2
\label{eq:appendix_mean_bound}
\end{equation}
\noindent where $\bar{x}=\frac{1}{n}\sum_{k=1}^{n}x_k$.

\vskip 10pt
It is known that $f^{(\ell)}$ and $c^{(\ell)}_i$ denote the query feature vector and the codeword $c_i$ at the $\ell$-th layer of the corresponding pyramid representations, $0 \leq \ell \leq 5$, respectively. 
Let the difference vector between $f^{(\ell)}$ and $c^{(\ell)}_i$ be denoted by $d^{(\ell)}=f^{(\ell)}-c_i^{(\ell)}$.

\noindent\ For the 4-to-1 average pooling operation from layer $\ell-1$ to layer $\ell$, $1 \leq \ell \leq 4$, each element $d_j^{(\ell)}$ is obtained by averaging four corresponding elements in $d^{(\ell-1)}$. 
That is,

\begin{equation}
d_j^{(\ell)}
=
\frac{1}{4}
\sum_{k=1}^{4} x_{j,k},
\end{equation}

\noindent
where $x_{j,1},x_{j,2},x_{j,3},$ and $x_{j,4}$ are the four corresponding elements in the $j$-th quadrant of $d^{(\ell-1)}$. 
Applying Eq.~(\ref{eq:appendix_mean_bound}) with $n=4$ yields

\begin{equation}
4\big(d_j^{(\ell)}\big)^2
\le
\sum_{k=1}^{4}x_{j,k}^2 .
\end{equation}

\noindent
Summing the above inequality over all quadrants in $d^{(\ell -1)}$ yields

\begin{equation}
4\sum_j \big(d_j^{(\ell)}\big)^2
\le
\sum_j\sum_{k=1}^{4}x_{j,k}^2 .
\end{equation}

\noindent
Consequently, it yields

\begin{equation}
4\|d^{(\ell)}\|_2^2
\le
\|d^{(\ell-1)}\|_2^2 .
\end{equation}

\noindent
Substituting $d^{(\ell)}=f^{(\ell)}-c_i^{(\ell)}$, it yields

\begin{equation}
4\|f^{(\ell)}-c_i^{(\ell)}\|_2^2
\le
\|f^{(\ell-1)}-c_i^{(\ell-1)}\|_2^2,
\quad
\ell=1,2,3,4 .
\label{eq:appendix_level_bound}
\end{equation}

\vskip 10pt

For the top layer, the 1-D representation is obtained by averaging the six elements at the $4$-th layer. 
Applying Eq.~(\ref{eq:appendix_mean_bound}) with $n=6$ yields

\begin{equation}
6\|f^{(5)}-c_i^{(5)}\|_2^2
\le
\|f^{(4)}-c_i^{(4)}\|_2^2 .
\label{eq:appendix_top_bound}
\end{equation}

\noindent
Finally, by recursively applying Eq.~(\ref{eq:appendix_level_bound}) from layer $1$ to layer $4$, and combining it with the top-layer bound in Eq.~(\ref{eq:appendix_top_bound}), we obtain

\begin{equation}
\begin{split}
6 \cdot 4^4\big\|f^{(5)}-c_i^{(5)}\big\|_2^2
&\le 4^4 \big\|f^{(4)}-c_i^{(4)}\big\|_2^2 \\
&\le 4^3 \big\|f^{(3)}-c_i^{(3)}\big\|_2^2 \le 4^2 \big\|f^{(2)}-c_i^{(2)}\big\|_2^2 \\
&\le 4 \big\|f^{(1)}-c_i^{(1)}\big\|_2^2 \le \big\|f-c_i\big\|_2^2 .
\end{split}
\label{eq:appendix_distance_chain}
\end{equation}

\noindent
We have proved Proposition~\ref{prop:pyramid_distance_property}. 
\hfill $\blacksquare$

\nocite{*}
\bibliographystyle{ieeetr}
\bibliography{ref}


\end{document}